\documentclass[11pt,a4paper]{article}
\usepackage[T1]{fontenc}
\usepackage{newtxtext,newtxmath}
\usepackage{ermis-report}
\usepackage{booktabs,tabularx}
\usepackage{graphicx}
\usepackage{xcolor}
\usepackage{tikz}
\usetikzlibrary{arrows.meta,positioning,fit,backgrounds}
\usepackage{xurl}
\usepackage[colorlinks=true,linkcolor=ermisviolet,citecolor=ermisviolet,urlcolor=ermisviolet,pdfborder={0 0 0}]{hyperref}
\usepackage{enumitem}
\setlist{itemsep=1pt,topsep=3pt}
\usepackage{caption}
\newcommand{\opt}[1]{\texttt{#1}}

\title{Ermis Voice: Listening and Turn-Boundary Control for CPU-Based Telephone Voice Agents}
\reportkind{Technical Report}
\reportshort{Ermis Voice Technical Report}
\reportlinks{\href{https://github.com/Ermisai/ermis-voice-bench}{Code: github.com/Ermisai/ermis-voice-bench}\quad\textbar\quad\href{https://huggingface.co/datasets/ermis-ai/ermis-voice-bench}{Dataset: huggingface.co/datasets/ermis-ai/ermis-voice-bench}}
\author{\raggedright Lucas Rafael Stefanel Gris, Frederico Santos De Oliveira, Daniel Casanova, Beatriz Almeida Felício, Alef Iury Ferreira, Raul C\'esar Reis Mata\\[3pt]{\small\color{ermisgray}Ermis Research}}
\date{December 2026}

\begin{document}
\maketitle

\begin{abstract}
Running telephone voice agents entirely on commodity CPUs requires resolving the vast majority of conversational turns
locally without invoking a cloud LLM. Because Ermis Voice delegates $99.3\%$ of caller turns to its local voice and
decision layers---reducing voice-layer compute cost to $\text{US\$ }0.0002\text{--}0.0014/\text{min}$ on standard
$16\text{-vCPU}$ AMD EPYC Turin servers---task success becomes strictly bounded by \emph{listening} (recognising short
answers and dictated data over degraded $8\text{ kHz}$ $\mu$-law lines) and \emph{turn-boundary control} (not
interrupting callers during hesitations). Crucially, chasing raw response latency undermines both: on human speech
(\texttt{eot-bench}), our fastest-deciding profile (\opt{latency}) closes the turn prematurely on $45.0\%$ of mid-turn
pauses versus $17.8\%$ for the \opt{balanced} production default, despite nearly identical calibrated latencies and a
statistical tie on simulated calls. We evaluate this thesis across $2{,}039$ simulated calls and $1{,}492$
human-recorded samples in Brazilian Portuguese and English. In $240$ calls paired with a text oracle, $13\%$
($32/240$, $95\%$ Wilson CI $9.6\text{--}18.2\%$) failed only with audio versus $2\%$ with perfect text ($p<0.05$),
while an empirical negative control in English---pairing an untuned $16\text{ kHz}$ recogniser with $8\text{ kHz}$
telephony audio---dropped strict completion to $39.1\%$ (and $13\%$ with the untuned Zipformer) and raised
interruptions to $46.5\%$ even when the LLM chose the right tool $90.9\%$ of the time. On $92$ paired calls, the
three-layer hierarchy cut LLM invocations from $58\%$ to $0.7\%$ of turns ($\approx 80\times$ lower LLM cost,
$0.59\text{ s}$ lower median turn latency) with no significant difference in task success ($65.2\%$ vs.\ $59.8\%$,
$p=0.38$). In production, the API sustained $16$ concurrent calls at p50 $0.36\text{ s}$ / p95 $0.43\text{ s}$ (end of
speech to first audio) and completed $48/48$ calls with a real LLM (\texttt{Gemini 2.5 Flash}) answering every turn
(median $1.1\text{ s}$). We state validity limits explicitly: latency and synthesis were not varied in the same
experiments, \texttt{eot-bench} operating points are tuned post-hoc (exceeding the false-cut budget in $40\text{--}50\%$
of held-out splits, as with published detectors), and production load tests ran in-cloud without live PSTN transit.
\end{abstract}

\vspace{0.6em}
\noindent\fcolorbox{ermisviolet}{ermismist}{\begin{minipage}{\dimexpr\linewidth-2\fboxsep-2\fboxrule\relax}
\small\textsf{\textbf{\color{ermisviolet}Key results}}
\begin{itemize}[leftmargin=1.2em,itemsep=1pt,topsep=2pt]
  \item \textbf{Realistic production load.} With a real LLM (\texttt{Gemini 2.5 Flash}) answering every turn, the
        production API completed all calls up to $48$ concurrent ($48/48$); median end of speech to reply
        $\approx 1.1$~s including the LLM, of which $\approx 0.45$~s is Ermis Voice (Section~\ref{sec:prod}).
  \item \textbf{Most turns need no LLM.} The three-layer hierarchy answered $99.3\%$ of caller turns without the
        customer's LLM; against an LLM on every turn it was $0.59$~s faster at the median ($95\%$ CI $0.54$--$0.64$),
        with $\approx 80\times$ lower LLM cost and no significant difference in task success ($65.2\%$ vs.\ $59.8\%$,
        $p=0.38$, $92$ paired calls) (Section~\ref{sec:decide-llm}).
  \item \textbf{Listening on telephone audio.} Listen Flash reaches $20.2\%$ WER on $500$ real call-centre utterances,
        against $24.3\%$ for Whisper large-v3-turbo (non-overlapping $95\%$ bootstrap intervals) (Section~\ref{sec:quality}).
  \item \textbf{A single latency number can mislead.} On human speech, the profile with the lowest decision latency
        closes the turn on $45.0\%$ of mid-turn pauses against $17.8\%$ for \opt{balanced} ($400$ turns each), although
        both tie on simulated calls; the production default is therefore \opt{balanced} (Section~\ref{sec:eot-trap}).
  \item \textbf{Capacity on commodity CPUs.} $24$ concurrent calls with Flash voices or $12$ with Pro on one
        $16$-vCPU AMD EPYC Turin machine, at a voice-layer compute cost of US\$~$0.0002$--$0.0014$/min (Section~\ref{sec:cost}).
\end{itemize}
\end{minipage}}
\vspace{0.6em}

{\hypersetup{linkcolor=ermisnavy}\setcounter{tocdepth}{1}\tableofcontents}
\vspace{1.5em}

\section{Introduction}

Building voice agents for real telephony imposes a distinct set of constraints: the system must understand a noisy,
narrowband $8\text{ kHz}$ $\mu$-law channel, separate mid-sentence hesitations from turn endings, handle interruptions
and background babble, and respond within fractions of a second without dropping dictated data. Recent end-to-end
full-duplex conversational models~\cite{defossez2024moshi,roy2026personaplex,wang2024freezeomni} tackle this by modelling
audio directly in continuous streams, but they are computationally \textbf{heavy}: they require dedicated data-centre
GPUs (driving up per-minute cost and off-peak idle overhead) and are evaluated on clean $16\text{--}24\text{ kHz}$
wideband audio with an emphasis on acoustic response latency. Moreover, on Full-Duplex-Bench v1.0, open end-to-end
speech-to-speech models take the floor on $58\text{--}99\%$ of mid-sentence caller pauses~\cite{lin2025fdb,roy2026personaplex}
(Table~\ref{tab:fdb}), and commercial realtime speech models remain error-prone on multi-step tool use under human
disfluency, with self-correction the hardest case (GPT-Realtime succeeds on fewer than $59\%$ of those scenarios)~\cite{fdbv3}.

At the same time, there is a \textbf{practical gap for Brazilian Portuguese (pt-BR) over telephony}. Open full-duplex
models focus on English and Chinese, with no native pt-BR support (as of November 2026). At the other end, generic
cascade orchestration frameworks (such as Pipecat and LiveKit Agents~\cite{pipecat,livekit}) act as glue layers, leaving
each engineering team to assemble and tune echo handling, adaptive noise floors, $8\text{ kHz}$ end-of-turn detection,
and reliable extraction of dictated names, tax IDs, addresses, and dates in Portuguese.

Ermis Voice is designed specifically to fill this gap: a telephony voice layer that runs
entirely on standard server CPUs (no GPUs), natively ingests $8\text{ kHz}$ $\mu$-law, and is calibrated for Brazilian
Portuguese (with an experimental English build). Rather than coupling open-ended reasoning and waveform generation inside
one heavy model, it packages the telephony audio stack end to end and delegates only open turns to the customer's LLM or
backend via a three-layer decision hierarchy.

\textbf{Thesis.} This report examines one tightly coupled architectural claim: \emph{because Ermis Voice
resolves $99.3\%$ of caller turns locally to run on commodity CPUs and avoid per-turn LLM costs, task success is
strictly bounded by listening (recognition robustness on degraded $8\text{ kHz}$ channels) and by turn-boundary control
(not cutting callers during hesitations).} Consequently, optimising for a single acoustic latency number is
counterproductive: on human speech, our fastest-deciding profile (\opt{latency}) cuts callers off on $45.0\%$ of
mid-turn pauses against $17.8\%$ for \opt{balanced}, even though both show nearly identical calibrated latencies and
tie on simulated calls (Section~\ref{sec:eot-trap}). Latency and synthesis are not varied in our experiments, so the
report does not claim that they matter less.

\textbf{Contributions.}
\begin{itemize}
  \item \textbf{A telephone-native evaluation method with oracle failure attribution}: simulated callers with $15$
        personas, a calibrated $8\text{ kHz}$ channel, strict pairing and a text-oracle control, applied to $1{,}303$
        Portuguese calls ($18.8\text{ h}$ of audio) (Sections~\ref{sec:method} and~\ref{sec:ptbattery}).
  \item \textbf{Recognition and synthesis quality} of Ermis Listen (Flash, Pro) and Ermis Speak (Flash, Pro) on public
        Brazilian Portuguese sets and through a G.711 channel (Section~\ref{sec:quality}).
  \item \textbf{The three-layer hierarchy as a systems contribution}: edge audio isolation (typed WebSocket events and
        commands only) and a paired $92$-call comparison of Ermis Decide against an LLM on every turn ($0.7\%$ vs.\ $58\%$
        of turns reaching the LLM), delivering operational determinism alongside production latency
        (Sections~\ref{sec:decide-llm} and~\ref{sec:prod}).
  \item \textbf{Turn-boundary control on human speech}: \texttt{eot-bench} ($400$ Portuguese and $400$ English turns) and
        Full-Duplex-Bench v1.0 ($592$ samples), with the validity limits of each comparison stated next to the result
        (Section~\ref{sec:turns}).
  \item \textbf{Calibrated latency hides premature closures}: on human speech, configurations with close calibrated
        latency differ by up to $3.7\times$ in raw false cut-offs, a difference the simulated battery does not show; this
        led to the \opt{balanced} production default (Section~\ref{sec:eot-trap}).
  \item \textbf{Transcription modes in the call pipeline} on the current engine ($6$ arms $\times$ $92$ paired calls on
        an isolated $16$-vCPU AMD EPYC Turin test machine) (Section~\ref{sec:stt-modes}).
  \item \textbf{A customer sentiment label} compared with a human annotator on $415$ released utterances
        (Section~\ref{sec:sentiment}).
  \item \textbf{Capacity and compute cost as a consequence of the architecture}: one reference capacity figure,
        production latency, and compute cost kept apart from list price (Section~\ref{sec:cost}); cost derivations,
        other cloud CPUs and published prices are in Appendix~\ref{app:econ}.
  \item \textbf{External comparisons} on Full-Duplex-Bench v3 and an English battery, read as
        diagnostics rather than rankings (Section~\ref{sec:compare}). Unedited $8\text{ kHz}$ call recordings are
        available in the companion audio showcase.
\end{itemize}

\section{Platform architecture}

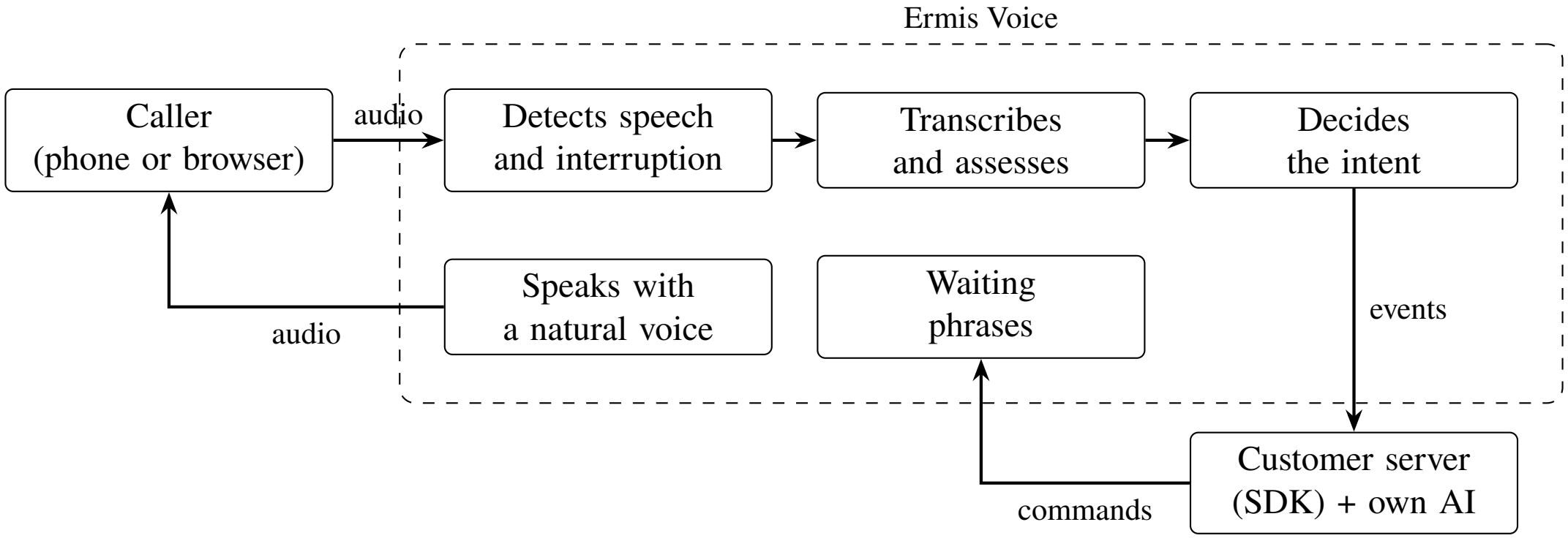
\begin{figure}[t]
\centering
\begin{tikzpicture}[
  box/.style={draw, rounded corners=2pt, align=center, font=\footnotesize, minimum height=8mm, text width=27mm},
  arr/.style={-{Stealth[length=2mm]}, thick}]
\node[box] (caller) {Caller\\(phone or browser)};
\node[box, right=10mm of caller] (listen) {Detects speech\\and interruption};
\node[box, right=4mm of listen] (trans) {Transcribes\\and assesses};
\node[box, right=4mm of trans] (dec) {Decides\\the intent};
\node[box, below=6mm of listen] (speak) {Speaks with\\a natural voice};
\node[box, right=4mm of speak] (wait) {Waiting\\phrases};
\begin{scope}[on background layer]
\node[draw, dashed, rounded corners, fit=(listen)(dec)(speak)(wait), inner sep=4mm, label={[font=\scriptsize]above:Ermis Voice}] (ermis) {};
\end{scope}
\node[box, below=22mm of dec] (app) {Customer server\\(SDK) + own AI};
\draw[arr] (caller) -- node[above, font=\scriptsize]{audio} (listen);
\draw[arr] (listen) -- (trans); \draw[arr] (trans) -- (dec);
\draw[arr] (dec) -- node[right, font=\scriptsize, align=left]{events} (app);
\draw[arr] (app.west) -| node[pos=0.25, below, font=\scriptsize]{commands} (wait.south);
\draw[arr] (speak.west) -| node[pos=0.25, below, font=\scriptsize]{audio} (caller.south);
\end{tikzpicture}
\caption{The platform as described in the public SDK documentation. Audio travels directly between the caller and
Ermis ($8\text{ kHz}$ $\mu$-law in $20\text{ ms}$ frames); typed events and commands travel between Ermis and the
customer's server.}
\label{fig:arch}
\end{figure}

Figure~\ref{fig:arch} follows the public SDK documentation (\texttt{ermis-voice-sdk}). A customer application creates a
session over REST and receives an audio WebSocket URL and a control WebSocket URL. Audio flows directly between the
telephone carrier (Twilio Media Streams or SIP gateway) or browser and Ermis as $8\text{ kHz}$ $\mu$-law in $20\text{ ms}$
frames, never passing through the customer's server; lightweight JSON events and commands flow over the control socket.
Ermis does not author open-ended agent dialogue: it listens, transcribes, assesses usability, classifies intents,
extracts structured data, and speaks.

\textbf{Audio stays out of the customer's server.} The separation in Figure~\ref{fig:arch} is deliberate: the
customer's application never receives or sends raw audio. It sees the call as a stream of typed events and answers with
commands, so its dialogue logic (and any LLM it uses) works on text and structured data. This keeps the
latency-sensitive audio path (listening, turn-taking, synthesis) inside the platform; in the paired battery of
Section~\ref{sec:decide-llm}, $99.3\%$ of caller turns were answered without calling the customer's LLM.

\textbf{Events and commands.} The customer receives typed events---speech started and ended, transcripts (with an
assessment of whether the utterance is usable), intent decisions, extracted data items (slots), barge-ins, waiting
phrases, silence after a question, noise calibration, per-turn timing breakdowns, usage, and warnings---and sends
commands to speak, ask a question with expected choices or an expected data item (\opt{expect\_slot}), request a
higher-precision reading of the next answer (\opt{expect\_precise}), announce a slow reply (\opt{thinking}), or end the
call.

\textbf{Three response layers.} From the fastest and least expensive to the most flexible: (1)~Layer~1: Ermis handles
unclear, drifting, off-topic, or silent turns autonomously using the customer's configured guard phrases (\opt{guard});
(2)~Layer~2, Ermis Decide: pre-defined answers or state transitions keyed by business intents, yes/no confirmation, or
expected choices and slots (\opt{custom\_intents}, \opt{ask(choices=\dots)}); and (3)~Layer~3: the customer's own AI or
backend logic, invoked from the customer's server on text, shielded by automatic waiting phrases (\opt{waiting}) when
external inference or tool execution exceeds a configurable threshold (default $800\text{ ms}$). Layers~1 and~2 answer
inside the platform, so a turn resolved there never waits for an LLM; Section~\ref{sec:decide-llm} measures how often
Layer~3 is still needed and what that changes.

\textbf{Minimal integration contract (control WebSocket).} In practice, the customer application interacts only with a
sequential stream of typed JSON events and commands, without handling RTP packets or $\mu$-law frames:
\begin{center}
\footnotesize
\setlength{\tabcolsep}{3pt}
\begin{tabularx}{\textwidth}{@{}l >{\ttfamily}l X@{}}
\toprule
Direction & \textrm{Message} & Role in the turn \\
\midrule
Client $\to$ Ermis & ask / expect\_slot & Prompts the caller while declaring expected choices or slot type (e.g., ID, time) \\
Ermis $\to$ Client & speech\_started / ended & Signals speech boundaries after echo and noise-floor handling \\
Ermis $\to$ Client & transcript + usability & Delivers text (fast or precise under \opt{expect\_precise}) and clarity flag \\
Ermis $\to$ Client & intent / slot & Layer~2 resolves transactional turns locally without invoking the customer's LLM \\
Client $\to$ Ermis & speak / thinking / end & Sends text reply for synthesis, slow-reply notice, or call termination \\
\bottomrule
\end{tabularx}
\end{center}

\textbf{Public session options.} Table~\ref{tab:options} lists the public options that govern listening, turn-taking,
and synthesis. Two recognition paths are available---a fast low-latency reading and a higher-precision reading---and
\opt{profile} / \opt{transcription\_priority} controls how they are combined. Likewise, two voice synthesis tiers are
exposed: a fast low-latency voice tier (Flash) and a higher-quality voice tier (Pro).

\begin{table}[t]
\centering\small
\caption{Public session options related to listening, timing, and voice synthesis (from the SDK documentation).}
\label{tab:options}
\begin{tabularx}{\textwidth}{l l X}
\toprule
Option & Default & Meaning \\
\midrule
\opt{profile} / \opt{transcription\_priority} & \texttt{balanced} & \texttt{latency}, \texttt{balanced}, \texttt{accuracy}, \texttt{local\_first}, \texttt{local\_only}: how fast and higher-precision readings are combined \\
\opt{precise\_wait\_ms} & profile-dependent (up to 800 ms) & Maximum time important answers wait for the higher-precision reading under latency priorities \\
\opt{turn\_detection} & \texttt{smart\_turn} & Learned turn-end detector (\texttt{smart\_turn}) or silence-only endpointing (\texttt{silence}) \\
\opt{vad.min\_silence\_ms} & 400 ms & Base silence threshold that closes the caller's turn \\
\opt{early\_turn} & on (\texttt{speculate}) & Transcribe and decide speculatively during a caller pause (\opt{pause\_ms}, default 160 ms); close early on a complete request or hold open on dictated data \\
\opt{barge\_in} & on, 150 ms & Continuous caller speech duration required to interrupt the agent (\opt{min\_speech\_ms}) \\
\opt{guard} & configurable & Autonomous handling of unclear, drifting, off-topic, or silent turns; gives up after \opt{max\_unclear} consecutive unclear turns (default 3) \\
\opt{vocabulary}, \opt{custom\_intents} & --- & Domain vocabulary terms (up to 200) and business intents (up to 20) \\
\opt{waiting} & 800 ms & Spoken waiting fillers while the customer's Layer~3 reply or tool call is still running \\
\opt{partial\_transcripts}, \opt{auto\_decide} & off, on & Streaming partial text; automatic Layer~2 intent decision on every usable utterance \\
\bottomrule
\end{tabularx}
\end{table}

\section{Related work and compared architectures}

To contextualise the comparisons in Sections~\ref{sec:turns} and~\ref{sec:compare}, we briefly summarise the architecture
of each system family evaluated alongside Ermis Voice.

\textbf{Open full-duplex speech-to-speech models} (GPU, $16\text{--}24\text{ kHz}$)\textbf{.} This class bypasses intermediate
text transcription to generate speech directly on GPUs. \textbf{dGSLM}~\cite{nguyen2023dgslm} introduced a two-channel
generative spoken dialogue model (user and agent) with cross-attention across audio streams.
\textbf{Moshi}~\cite{defossez2024moshi} uses a hierarchical dual-stream Transformer over neural audio codec tokens (Mimi)
at $24\text{ kHz}$, jointly predicting speech and an internal text monologue. \textbf{PersonaPlex}~\cite{roy2026personaplex}
extends that dual-stream backbone with explicit voice and role prompting before the dialogue. By contrast,
\textbf{Freeze-Omni}~\cite{wang2024freezeomni} keeps a pretrained text LLM frozen and attaches chunk-level speech
encoders and decoders to preserve text reasoning. While these models achieve low acoustic latency on broadband audio,
they require GPUs per session, take the turn on $58\text{--}99\%$ of mid-sentence pauses in Full-Duplex-Bench
v1.0~\cite{lin2025fdb,roy2026personaplex}, and target English or Chinese (none supports pt-BR as of November 2026).

\textbf{Commercial realtime and multimodal cloud models.} \textbf{GPT-Realtime}~\cite{zhang2026lws} and \textbf{Gemini
Live}~\cite{lin2025fdb} provide managed native audio-to-audio sessions on cloud GPUs/TPUs, while \textbf{Ultravox} feeds
an audio encoder directly into an LLM input space to avoid an intermediate ASR step. On multi-step tool calling under
disfluent human speech~\cite{fdbv3} (Table~\ref{tab:task}), these systems reach Pass@1 of $0.41\text{--}0.60$, with wide
variation in interruption rates ($13.5\text{--}47.9\%$).

\textbf{Cascaded and modular voice systems.} Unmute~\cite{unmute2025,zeghidour2025dsm},
FireRedChat~\cite{fireredchat2025}, X-Talk~\cite{xtalk2025}, and Voice-Light~\cite{voicelight2026} show that modular
cascades equipped with learned turn-taking and speculative processing reach sub-second response latency while retaining
full text-level controllability and tool use; X-Talk further reports dialogue performance on par with or exceeding
end-to-end systems~\cite{xtalk2025}. Salesforce AI Research reports a $755\text{ ms}$ pipelined enterprise cascade on
GPUs~\cite{salesforce2026enterprise}. Open orchestration frameworks such as \textbf{LiveKit Agents}~\cite{livekit} and
\textbf{Pipecat}~\cite{pipecat} wire independent VAD, STT, LLM, and TTS services, whereas commercial platforms (Vapi,
Retell, Bland, ElevenLabs) package that orchestration with per-minute pricing. Ermis Voice belongs to the modular
telephony family, replacing naive synchronous queues with 100\% CPU execution, two-stage speculative turn detection, and
local intent/slot resolution before invoking an LLM.

\textbf{Benchmarks for voice agents.} Full-Duplex-Bench v1.0, v1.5, and v3~\cite{lin2025fdb,fdbv15,fdbv3} evaluate
pause handling, backchannels, smooth turn-taking, user interruption, overlap handling, and multi-step tool calling
under real human disfluency. $\tau$-Voice~\cite{tauvoice} and EVA-Bench~\cite{evabench} evaluate multi-turn task
completion with simulated callers. TurnBench~\cite{turnbench}, SID-Bench~\cite{sidbench}, and
\texttt{eot-bench}~\cite{eotbench} evaluate end-of-turn and interruption detection on human speech, while
OpenBenchmarks~\cite{openbenchmarks} measures caller-side voice-to-voice latency over real PSTN calls.

\section{Evaluation methodology}\label{sec:method}

\textbf{Authorship and conflict of interest.} This report was written by Ermis Research, part of the company that
develops and sells Ermis Voice. The test design, agents, personas, scoring rules and the evaluated system come from the
same team, which creates a risk of development bias (``teaching to the test''). To limit it, the primary metrics are
rule-verified rather than judged, runs are paired, public benchmarks are included, and every comparison states how it
was obtained; prices are included as context, not as scientific results. The remaining threats are listed in
Section~\ref{sec:limits}.

\textbf{Test machines.} Table~\ref{tab:machines} lists the hardware used in this report under neutral labels. Functional
results (task completion, false cut-offs, takeover rates) come mostly from the Xeon, a dual-socket Intel Xeon test server; on this server we only compare configurations
with each other, and its absolute latencies are not representative of production. For that reason, \emph{all latency, capacity and cost figures in the body of the report are taken from the
dedicated Turin machine} (and, for the preliminary cross-architecture runs, Genoa, Xeon 8358, Xeon 6354 and AmpereOne) or from the production API
(Section~\ref{sec:prod}).

\begin{table}[h]
\centering\footnotesize
\setlength{\tabcolsep}{4pt}
\caption{Test machines and their role in this report.}
\label{tab:machines}
\begin{tabularx}{\textwidth}{lp{0.40\textwidth}X}
\toprule
Label & Hardware & Used for \\
\midrule
Xeon & Intel Xeon Gold 6230R 2.1 GHz (Cascade Lake), dual-socket test server & Functional evaluations: English battery, \texttt{Full-Duplex-Bench} v1.0/v3, part of \texttt{eot-bench} \\
Turin & AMD EPYC 9J45 (Turin, Zen~5), $16$ dedicated vCPUs, $30$ GB RAM (OCI) & Reference for latency, capacity and cost; Decide vs.\ LLM; part of \texttt{eot-bench} \\
Genoa & AMD EPYC 9J14 (Genoa, Zen~4), $16$ vCPUs (OCI) & Preliminary capacity run (raw data not released) \\
Xeon 8358 & Intel Xeon Platinum 8358 (Ice Lake), $16$ vCPUs (OCI) & Preliminary capacity run (raw data not released) \\
Xeon 6354 & Intel Xeon Gold 6354 3.6 GHz (Ice Lake), $16$ vCPUs (OCI) & Preliminary capacity run (raw data not released) \\
AmpereOne & AmpereOne A192-32X (ARM), $16$ cores (OCI) & Preliminary capacity run (raw data not released) \\
\bottomrule
\end{tabularx}
\end{table}

\subsection{Simulated telephone battery}
\begin{itemize}
  \item \textbf{Callers and personas.} Scripted callers answer the agent's questions with sampled personal and
        transactional data across fifteen personas (cooperative, hesitant, monosyllabic, interrupting, elderly,
        dictating numbers/emails, noisy environment, changing mind mid-call, speaking all at once, \dots). Hesitations
        are synthesised as separate acoustic segments stitched with controlled $250\text{--}1200\text{ ms}$ silent
        gaps and filled pauses so turn detectors face genuine acoustic pauses rather than compressed punctuation. Four
        multi-turn customer-service agents cover appointment scheduling, food ordering, duplicate billing, and IVR call
        routing.
  \item \textbf{Calibrated telephone channel.} Caller audio passes through a physical telephone channel model:
        $300\text{--}3400\text{ Hz}$ bandpass filtering, $8\text{ kHz}$ $\mu$-law quantisation, stationary line noise
        at three severity levels---clean ($28\text{--}35\text{ dB}$ SNR), noisy
        ($18\text{--}22\text{ dB}$ SNR with overlapping background conversation babble), and bad
        ($12\text{--}15\text{ dB}$ SNR with loud background speech, clicks, bursty packet loss, $100\text{--}400\text{ ms}$
        drop-outs, and acoustic echo from the agent's own voice). The levels were set to approximate call-centre WER,
        but we did not verify the calibration: the first-text WER on the clean channel in the capacity runs was
        $35\text{--}42\%$ (Section~\ref{sec:limits}).
  \item \textbf{Strict pairing.} Across parameter sweeps and release comparisons, the exact same call (caller voice,
        uttered text, hesitation timings, and channel noise seed) is replayed under every configuration.
  \item \textbf{Scoring and oracle attribution.} Every call is scored automatically by deterministic rule checks on the
        final extracted state (name, CPF/account, address, order items, appointment time), an LLM judge (secondary; not
        validated against human annotation),
        caller-perceived latency from dual-channel stereo recordings (end of caller speech to first audible agent sample),
        and counts of unheard utterances, cut turns, phantom utterances, and false barge-ins. An oracle run that feeds
        the ground-truth text directly into Layer~2 isolates acoustic/listening errors from intent-decision and script
        errors.
\end{itemize}

\subsection{Public benchmark adapter and CPU baseline}
Because standard public voice benchmarks are in English and distribute $16\text{--}48\text{ kHz}$ wideband audio, we
built an English configuration of Ermis Voice (exposed via session option \opt{language="en-US"}) and a unified
real-time telephony adapter. For every benchmark sample, the adapter downsamples the user audio to $8\text{ kHz}$
$\mu$-law, streams it over WebSocket in $20\text{ ms}$ real-time ticks, and records the agent's $8\text{ kHz}$
time-synchronised audio output. Ermis Voice is therefore evaluated at $8\text{ kHz}$, whereas published reference
numbers for other models are measured on wideband audio; on the public recognition sets the telephone channel itself
cost at most $1.5$ WER points (Table~\ref{tab:listen-wer}).

Table~\ref{tab:matrix} summarises the full experimental matrix across Portuguese and English evaluations, clarifying
sample sizes, audio conditions, hardware nodes, and which open-source or commercial baselines were run under identical
vs.\ published protocols. Release plans are stated under Reproducibility (Section~\ref{sec:limits}).

\begin{table}[t]
\centering\scriptsize
\setlength{\tabcolsep}{2.2pt}
\caption{Experimental matrix across all evaluations in this report. ``Paired'' indicates identical audio/noise seeds;
``Published'' indicates reference numbers from external benchmark repositories ($16\text{--}24\text{ kHz}$).
$^\dagger$Preliminary; only Turin data released.
The $2{,}039$ simulated calls of the abstract are $1{,}303+460+184+92$. The $1{,}492$ human samples are $400+400$ (\texttt{eot-bench}) $+\,592$ (FDB v1.0) $+\,100$ (FDB v3).}
\label{tab:matrix}
\resizebox{\linewidth}{!}{%
\begin{tabular}{llrrll}
\toprule
Evaluation & Lang. & $N$ & Audio / Channel & Hardware & Baselines Compared \\
\midrule
Battery 2 + Oracle & pt-BR & 1{,}303 & 8 kHz sim.\ PSTN (3 levels) & CPU (dev.\ run) & Intra-system + text oracle (240) \\
Transcription Modes (Sec.~\ref{sec:stt-modes}) & pt-BR & 552 & 8 kHz sim.\ PSTN (paired) & Turin (16 vCPU) & 6 arms ($92$ paired each) \\
Decide vs.\ LLM (Sec.~\ref{sec:decide-llm}) & pt-BR & 184 & 8 kHz sim.\ PSTN (paired) & CPU (Turin) & Ermis Decide vs.\ every-turn LLM ($92$ each) \\
English Battery & EN & 92 & 8 kHz sim.\ PSTN (untuned, en-US voices) & CPU (Xeon) & Untuned baseline only \\
\texttt{eot-bench} (PT / EN) & PT, EN & 400+400 & 8 kHz $\mu$-law (human) & Xeon + Turin & Published open-source \& cloud (16 kHz) \\
\texttt{Full-Duplex-Bench} v1.0 & EN & 592 & 8 kHz $\mu$-law (human) & CPU (Xeon) & Published GPU/TPU full-duplex models + open CPU cascade \\
\texttt{Full-Duplex-Bench} v3 & EN & 100 & 8 kHz $\mu$-law (human) & CPU (Xeon) & Published cloud GPU/TPU \& cascades \\
Turin Standardized Sweep & --- & 4--96 t. & 8 kHz $\mu$-law (4 turns/call) & Turin (16 vCPU) & Flash vs.\ Pro (isolated CPU) \\
OCI Multi-Arch Capacity$^\dagger$ & --- & 6--40 c. & 8 kHz $\mu$-law (4 turns/call) & 5 OCI VMs & Cross-CPU + GPU cost comparison \\
Production API & pt-BR & 400+645 t. & 8 kHz (\opt{latency}) & Production & Sustained $16\times25$ + realistic $8\to48$ (real LLM) \\
\bottomrule
\end{tabular}}
\end{table}

\section{Where calls fail: listening and turn boundaries}\label{sec:ptbattery}

\begin{table}[t]
\centering\small
\caption{Battery~2 on Brazilian Portuguese ($1{,}303$ calls in seven configurations, $18.8\text{ h}$ of audio, a development
run with an earlier engine version, \texttt{0.4.2}); rows are for the default configuration at the time (\opt{latency}, $n=296$ calls). The per-channel and
per-task cells come from the same $296$ calls; their exact cell sizes were not kept in the logs available to us, so no
per-cell interval is given.}
\label{tab:battery}
\begin{tabular}{lr}
\toprule
Calls completed correctly (all task data verified) & 71\% (210/296; 95\% Wilson CI 65.5--75.8\%) \\
\quad clean / noisy / bad channel & 81\% / 68\% / 58\% \\
\quad billing / call routing / food order / scheduling & 97\% / 89\% / 59\% / 36\% \\
Caller utterances not heard & 12\% (6.7\% on the clean channel) \\
Turns closed at a pause before the caller finished & 13\% (54\% for the hesitant persona) \\
\bottomrule
\end{tabular}
\end{table}

Table~\ref{tab:battery} summarises the Portuguese battery. On $240$ paired calls compared against the text oracle
(Table~\ref{tab:oracle}), $80\%$ succeeded with both audio and oracle text, $13\%$ failed only with audio
(misrecognition in $18$ calls, premature turn closing in $10$, missed speech in $4$), and $2\%$ failed when given
perfect text; the remaining $5\%$ are not attributed in this analysis. Audio-only failures are therefore $32$ of the
$48$ failed calls. The oracle replay spans engine releases up to \texttt{0.5.3}.

\textbf{Attribution method.} Attribution is automatic. A call that succeeds with the oracle and fails with audio is
assigned to the audio path; the first turn in which the audio run diverges from the oracle run decides the category:
an utterance that was not heard (missed speech), a turn closed before the caller finished (premature turn closing), or
a wrong transcript (misrecognition). The categories are defined on recognition and turn events, so this analysis has
no latency category and cannot rule latency in or out.

\begin{table}[t]
\centering\small
\caption{Text-oracle attribution on $240$ paired Portuguese calls. Percentages as recorded in the analysis; counts for
the audio-only row are exact ($18+10+4$). $95\%$ Wilson intervals.}
\label{tab:oracle}
\begin{tabular}{lrr}
\toprule
Outcome & Share & 95\% CI \\
\midrule
Succeeded with audio and with oracle text & $80\%$ ($\approx 192$) & $74.5\text{--}84.6\%$ \\
Failed only with audio (misrecognition $18$, turn closed early $10$, missed speech $4$) & $13.3\%$ ($32$) & $9.6\text{--}18.2\%$ \\
Failed with perfect text & $2\%$ ($\approx 4\text{--}5$) & $0.6\text{--}4.8\%$ \\
Not attributed & $5\%$ ($\approx 12$) & --- \\
\bottomrule
\end{tabular}
\\[3pt]
{\footnotesize Exact McNemar test on the discordant pairs: $32$ audio-only failures against $\le 5$ failures with
perfect text gives $p<10^{-5}$; even if all $12$ unattributed calls were counted as the opposite discordant direction
($32$ vs.\ $17$), $p=0.044$.}
\end{table}

\textbf{Reading against the thesis.} The oracle split is the most direct evidence for the thesis of this report:
the same $240$ calls fail when the agent must listen in $13\%$ of cases ($95\%$ CI $9.6\text{--}18.2\%$) and when it is
given the caller's words in $2\%$ (Table~\ref{tab:oracle}). Completion also differs across tasks ($97\%$ billing,
$89\%$ call routing, $59\%$ food ordering, $36\%$ scheduling), but tasks differ in length, number of slots and wording,
and this spread is not attributed to a cause here. The oracle analysis does not vary latency, so it shows that
listening accounts for most of the failures observed here, not that latency is irrelevant.

\textbf{Progress across engine releases.} On paired regression batteries across successive engine releases (up to
\texttt{0.5.3}, which improved echo handling, dictation and noise adaptation), under continuous background conversation
at $20\text{ dB}$ SNR, completed calls rose from $1/16$ to $14/16$ (single run per release; Fisher exact
$p<10^{-5}$).

\section{Speech recognition and synthesis quality}\label{sec:quality}

Section~\ref{sec:ptbattery} attributes most audio-only failures to recognition. This section reports the accuracy of the speech recognisers (Ermis Listen) and the intelligibility and predicted
quality of the voices (Ermis Speak), measured in isolation, outside the call pipeline. Every system ran on the
same CPU of a dual-socket Intel Xeon test server, one utterance at a time, with fixed cores per system. All results are for Brazilian
Portuguese, except the English voices at the end of Section~\ref{sec:quality-speak}, which were measured on a
test machine only.

\subsection{Ermis Listen: word and character error rates}

\paragraph{Systems.} \emph{Ermis Listen Flash}, the fast recogniser, and \emph{Ermis Listen Pro}, the
higher-precision recogniser, called through the public Ermis API (no text refinement).

\paragraph{Data.} Two public Brazilian Portuguese sets, so the figures can be reproduced: 500 utterances drawn at
random (fixed seed) from the Common Voice~\cite{ardila2020commonvoice} Portuguese test split (read speech, 40~min) and 500 from the CORAA~v1.1
test split~\cite{candido2023coraa} (spontaneous and interview speech, 27~min). Each set was scored in two conditions: the original
16~kHz audio, and a telephone channel (resampled to 8~kHz, G.711 $\mu$-law encoded and decoded, then returned to
16~kHz as the recognisers receive it in a call). We also report two \textbf{private} sets of real Brazilian
telephony that are \textbf{not distributed}: CallCenter (500 utterances from a private dataset of telephone calls) and
WPP (198 voice messages: spontaneous speech recorded on mobile phones, a private set).
Only aggregate metrics leave the evaluation machine.

\paragraph{Metrics.} WER and CER after the same normalisation of reference and hypothesis: Unicode NFC, lowercase,
integers written out in words, every character that is not a letter, digit or space replaced by a space,
whitespace collapsed; accents are kept. Brackets give 95\% bootstrap intervals of the corpus WER over utterances
(1{,}000 resamples). Latency is the
time to transcribe the whole utterance for Flash; for Pro it includes the network round trip to the API, so it is
not comparable with Flash.

\begin{table}[t]
\centering\small
\setlength{\tabcolsep}{4pt}
\caption{Ermis Listen, WER / CER (\%), with $95\%$ bootstrap intervals for WER (1{,}000 resamples of utterances).
Lower is better; bold: best per row. 8~kHz = G.711 telephone channel. CallCenter (500 utterances from a private dataset of telephone calls) and WPP (198 voice messages, spontaneous speech recorded on mobile phones) are private sets (not distributed); Listen Flash
was tuned on in-domain telephone and voice-message data; the test partitions were held out. \emph{Whisper large-v3-turbo} provides an external open-weights reference evaluated on the same splits and normalisation.}
\label{tab:listen-wer}
\resizebox{\linewidth}{!}{%
\begin{tabular}{l c c c}
\toprule
Set & Listen Flash & Listen Pro & Whisper large-v3-turbo \\
\midrule
Common Voice~\cite{ardila2020commonvoice} pt, 16~kHz & 12.9 [11.1, 14.8] / 4.9 & \textbf{3.8} [3.0, 4.7] / \textbf{1.2} & 6.5 [5.3, 8.0] / 2.5 \\
Common Voice~\cite{ardila2020commonvoice} pt, 8~kHz & 14.5 [12.5, 16.7] / 6.0 & \textbf{4.8} [3.8, 5.8] / \textbf{1.7} & 8.9 [7.5, 10.7] / 3.6 \\
CORAA~\cite{candido2023coraa} test, 16~kHz & 22.0 [20.1, 24.1] / 12.4 & \textbf{14.9} [13.3, 16.8] / \textbf{7.3} & 22.8 [20.8, 25.0] / 13.2 \\
CORAA~\cite{candido2023coraa} test, 8~kHz & 24.9 [22.7, 27.4] / 14.1 & \textbf{16.3} [14.5, 18.3] / \textbf{7.9} & 26.4 [24.1, 29.0] / 15.2 \\
\midrule
CallCenter (private) & \textbf{20.2} [19.2, 21.3] / \textbf{12.0} & 22.0 [20.9, 23.2] / 12.6 & 24.3 [23.1, 25.6] / 14.8 \\
WPP (private) & 15.3 [13.4, 17.5] / 7.1 & \textbf{13.0} [11.2, 15.0] / \textbf{5.8} & 16.3 [14.5, 18.2] / 8.7 \\
\midrule
Latency p50 / p95 (s), public sets & 0.20--0.35 / 0.63--0.66 & 1.3--1.6 / 2.2--2.3$^\dagger$ & --- \\
Real-time factor (CPU) & 0.08 & --- & --- \\
\bottomrule
\multicolumn{4}{l}{\footnotesize $^\dagger$ Through the public API, including the network round trip.}
\end{tabular}}
\end{table}

\paragraph{Findings.} Listen Pro is the most accurate on read speech (3.8\% and 4.8\% WER on Common Voice),
spontaneous speech (14.9\% and 16.3\% on CORAA), and voice messages (13.0\% on WPP), outperforming
\emph{Whisper large-v3-turbo} across all six sets. On the private telephone-call set (CallCenter), the updated Listen Flash
reaches \textbf{20.2\%} WER (vs.\ 22.0\% for Listen Pro and 24.3\% for Whisper, with
non-overlapping bootstrap intervals), and also beats Whisper on CORAA (22.0\% vs.\ 22.8\% at 16~kHz; 24.9\% vs.\ 26.4\%
at 8~kHz) and WPP (15.3\% vs.\ 16.3\%) while running at a real-time factor of $0.08$ on CPU (p50 $0.20$--$0.35\text{ s}$
on public sets and $0.99\text{ s}$ on CallCenter). Listen Flash returns an empty transcript on 4.0--4.6\% of CORAA
utterances and 1.0\% of CallCenter utterances; Pro returns none.

\subsection{Ermis Speak: intelligibility and predicted quality}\label{sec:quality-speak}

\paragraph{Protocol.} Each production voice read a fixed list of 200 public-domain Brazilian Portuguese sentences
(Common Voice~\cite{ardila2020commonvoice}, CC0 text): all 200 for the default voices Alex and Sarah, and the first 50 for each of the other 16
voices. Both tiers were measured: \emph{Ermis Speak Pro} and \emph{Ermis Speak Flash}, both with the service's default sampling settings, as in production. Intelligibility is a round
trip: an open-source recogniser that is not used anywhere in Ermis (Whisper large-v3-turbo~\cite{radford2023whisper}, int8 on CPU, greedy
decoding, language forced) transcribes the audio, and WER/CER are
computed against the input text with the normalisation above. Quality is a learned MOS predictor (UTMOS~\cite{saeki2022utmos}, 1--5
scale). Both are reported on clean 24~kHz audio and through the same 8~kHz G.711 telephone channel.

\begin{table}[t]
\centering\small
\caption{Ermis Speak, Brazilian Portuguese. Round-trip WER / CER (\%) and predicted MOS (UTMOS). ``All voices'':
18 voices $\times$ 50 sentences; ``Alex + Sarah'': 2 voices $\times$ 200 sentences.}
\label{tab:speak}
\begin{tabular}{l l c c c c}
\toprule
Tier & Voices & WER / CER clean & WER / CER 8~kHz & MOS clean & MOS 8~kHz \\
\midrule
Speak Pro & all voices & \textbf{3.0} / 1.0 & \textbf{3.0} / 1.0 & 3.24 & 2.78 \\
Speak Pro & Alex + Sarah & 2.7 / 1.0 & 2.8 / 1.1 & 3.44 & 2.97 \\
Speak Flash & all voices & 3.9 / 2.3 & 4.1 / 2.3 & 3.33 & 2.89 \\
Speak Flash & Alex + Sarah & 3.5 / 1.9 & 3.8 / 2.0 & 3.60 & 3.13 \\
\bottomrule
\end{tabular}
\end{table}

\paragraph{Findings.} Round-trip WER is at most 5.9\% for every voice over the phone channel: 3.0\% for Speak Pro
(95\% interval 2.6--3.4, bootstrap over sentences, 500 resamples) and 3.9\% for Speak Flash (3.3--4.5), and the
telephone channel adds at most 0.3 points.
Pro makes about half as many character errors as Flash; per voice, Pro ranges from 2.1\% to 4.4\% WER and Flash
from 1.7\% to 5.9\%. Predicted naturalness is slightly higher for Speak Flash (UTMOS 3.33 against 3.24), while
Speak Pro is more intelligible (WER 3.0\% against 3.9\%); the UTMOS gap is small, about 0.1 on the 1--5 scale
(higher for Flash in 14 of the 18 voices), and its 95\% paired bootstrap interval over voices, 0.00--0.19, only
just excludes zero. Predicted MOS drops by about 0.45 through the 8~kHz channel for both tiers.

\paragraph{English voices (test machine only; not offered in production).} We also measured the English voices John and
Emma with the English models of Ermis Speak Pro and Ermis Speak Flash, on a test machine; English synthesis is not
offered in production, and these figures are reported for reference only. The protocol is the one used for Portuguese: 100 public English prompts (CMU ARCTIC~\cite{kominek2004arctic})
per voice and tier, synthesised through the same service on one CPU core per request, transcribed back by an
independent reference recogniser that is not part of the product (Whisper large-v3-turbo~\cite{radford2023whisper}), and scored with a learned MOS predictor
(UTMOS), both on the original audio and after the 8~kHz G.711 telephone channel. Call latency was not measured. Both tiers are intelligible (about 2.5\% WER, at the level of the
Portuguese voices) and their difference is within the confidence intervals; the telephone channel lowers the
predicted MOS by about 0.3.

\begin{table}[t]
\centering\small
\caption{English voices (John, Emma; 200 sentences per tier), measured on a test machine with the English models;
not offered in production. WER/CER in \%, 95\% bootstrap interval over sentences (500 resamples) in brackets;
8~kHz = G.711 channel.}
\label{tab:speak-en}
\begin{tabular}{l c c c c}
\toprule
Tier & WER / CER, clean & WER / CER, 8~kHz & UTMOS clean / 8~kHz & RTF (1 core) \\
\midrule
Speak Pro & 2.5 [1.8, 3.2] / 0.9 & 2.9 [2.1, 3.7] / 1.0 & 4.23 / 3.92 & 1.35 \\
Speak Flash & 2.7 [1.9, 3.6] / 1.0 & 2.5 [1.7, 3.3] / 0.8 & 4.17 / 3.84 & 0.64 \\
\bottomrule
\end{tabular}
\end{table}

\paragraph{Limitations.} The public sets were sampled (500 utterances each). The private sets cannot be released,
and Listen Flash was tuned on in-domain telephone and voice-message data; the test partitions were held out. Listen Pro was measured through the public API, so its
latency includes the network. The round-trip WER depends on the reference recogniser, which ran with greedy
decoding; it compares tiers and voices under the same recogniser, and its absolute value includes that recogniser's
own errors. With 50 sentences per voice, per-voice $95\%$ intervals (bootstrap over sentences) have half-widths of
1.2--3.9 points. UTMOS was trained mostly on English and Japanese ratings and
is a relative indicator, not a listening test.

\section{The three-layer hierarchy: Ermis Decide versus an LLM on every turn}\label{sec:decide-llm}

The response hierarchy of Figure~\ref{fig:arch} is the main architectural choice of Ermis Voice: in the simulated
battery below, $99.3\%$ of caller turns were answered below the customer's LLM. The question it raises is whether that costs task success, and what it saves. This
section answers it with a paired experiment; the production latency of the same choice is in Section~\ref{sec:prod}.
This separation is not merely a cost optimisation: keeping $99.3\%$ of turns inside local Layers~1 and~2 is what
makes commodity-CPU deployment viable at scale (Section~\ref{sec:cost}), while placing the full burden of
conversational quality on local listening and turn-boundary control.

Ermis Voice does not need to call an LLM on every turn: Ermis Decide (Layer~2) resolves intents, choices, yes/no
answers and dictated data, the customer's script answers them, and the customer's LLM (Layer~3) is called only for
what the script cannot answer. To measure what this saves, we ran the pt-BR battery (Section~\ref{sec:method}) twice
with the same $92$ scenarios, voices, noise and seed (paired): \textbf{(B)~Ermis Decide}, where the LLM is called only
for open questions outside the script; and \textbf{(A)~LLM on every turn}, where every turn that reaches the customer's
application goes to the LLM (business context, call state, the caller's words and the script's next step), which writes
a short reply that precedes the script's next step. Both arms ran on the isolated $16\text{-vCPU}$ AMD EPYC Turin test
machine with the production recognisers (Listen Flash and Listen Pro), the \opt{balanced} profile and the same fast
commercial LLM, \texttt{Gemini 2.5 Flash}~\cite{gemini25flash}, as the external test component (no reasoning, at most $120$ output tokens, $4$~s timeout with the script's sentence as fallback), with
$3$ concurrent calls. Success is scored by the task rule and by the LLM judge (Section~\ref{sec:method}). Cost uses that
LLM's list price ($\text{US\$ }0.30$ per million input tokens and $\text{US\$ }2.50$ per million output tokens, the
provider's public price list as of 28 Nov.\ 2026).

\begin{table}[t]
\centering\footnotesize
\setlength{\tabcolsep}{4pt}
\caption{Ermis Decide vs.\ an LLM on every turn: paired pt-BR battery ($92$ calls per arm, Turin test machine,
production recognisers, \opt{balanced} profile, Dec.\ 2026). Success: $95\%$ Wilson intervals; paired tests: McNemar
exact test and Newcombe interval for paired proportions. Latency: end of caller speech to first agent audio (all
turns), measured at the client.}
\label{tab:decide-llm}
\begin{tabular}{@{}lrr@{}}
\toprule
 & (B) Ermis Decide & (A) LLM on every turn \\
\midrule
Task success, LLM judge & $65.2\%$ [$55.1$, $74.2$] & $59.8\%$ [$49.6$, $69.2$] \\
\quad discordant pairs (only B / only A), McNemar $p$ & \multicolumn{2}{c}{$13$ / $8$, $p=0.38$} \\
\quad difference B$-$A, $95\%$ CI (Newcombe, paired) & \multicolumn{2}{c}{$+5.4$ points [$-4.4$, $+15.1$]} \\
Task success, rule & $76.1\%$ [$66.4$, $83.6$] & $73.9\%$ [$64.1$, $81.8$] \\
\quad discordant pairs, McNemar $p$; difference B$-$A & \multicolumn{2}{c}{$11$ / $9$, $p=0.82$; $+2.2$ points [$-7.6$, $+11.9$]} \\
Caller turns answered with an LLM call & $0.7\%$ & $58\%$ \\
LLM calls per call & $0.05$ & $5.10$ \\
Tokens per LLM call (input / output) & $177$ / $26$ & $390$ / $12$ \\
LLM round trip p50 / p90 (s) & $0.69$ / $0.78$ & $0.67$ / $1.03$ \\
Turn latency p50 / p90 (s) & $0.97$ / $2.58$ & $1.56$ / $3.30$ \\
\quad difference of p50, A$-$B, $95\%$ CI$^\ast$ & \multicolumn{2}{c}{$0.59$~s [$0.54$, $0.64$]} \\
\quad turns without LLM, p50 (s) & $0.97$ ($n=574$) & $1.49$ ($n=269$) \\
\quad turns with LLM, p50 (s) & $1.47$ ($n=4$) & $1.59$ ($n=365$) \\
LLM cost per call (US\$) & $0.0000064$ & $0.00075$ \\
LLM cost per call minute (US\$) & $0.0000054$ & $0.00045$ \\
\bottomrule
\end{tabular}
\\[3pt]
{\footnotesize $^\ast$Bootstrap over the $92$ paired calls ($10{,}000$ resamples, turns kept with their call), because
turns of the same call are not independent.}
\end{table}

\begin{figure}[t]
\centering
\includegraphics[width=0.85\textwidth]{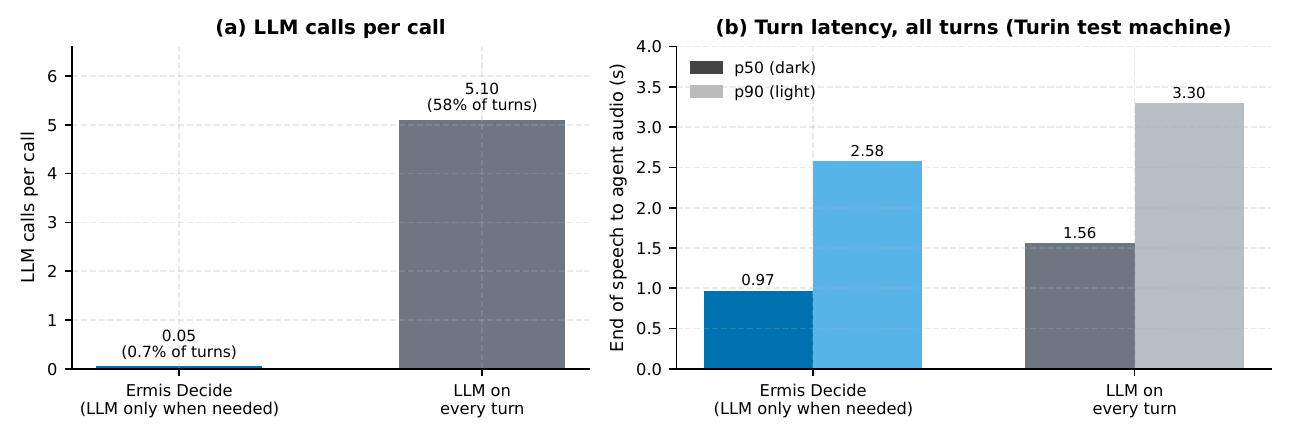}
\caption{Ermis Decide vs.\ an LLM on every turn (paired pt-BR battery, $92$ calls per arm, Turin test machine,
production recognisers, \opt{balanced} profile).}
\label{fig:decide-llm}
\end{figure}

Table~\ref{tab:decide-llm} and Figure~\ref{fig:decide-llm} show that with Ermis Decide the LLM was called in $0.7\%$
of caller turns ($0.05$ calls per call against $5.10$), about $94\times$ fewer calls and $\approx 80\times$ lower LLM
cost per call minute, while task success did not differ significantly ($65.2\%$ vs.\ $59.8\%$ by the judge, $p=0.38$;
difference $+5.4$ points, $95\%$ CI $-4.4$ to $+15.1$; $76.1\%$ vs.\ $73.9\%$ by the rule, $p=0.82$). Median turn
latency was $586$~ms lower ($975$ vs.\ $1561$~ms; $95\%$ CI $539\text{--}640$~ms, bootstrap over calls).
Caveats: (i)~the test machine is not the production deployment; absolute latencies are only comparable between these
two arms (production latency is in Section~\ref{sec:prod}); (ii)~arm~A is a lower bound on the cost of an LLM-driven agent: the LLM writes one
short sentence without the conversation history, and the state still comes from Ermis Decide, because the simulated
caller recognises the agent's questions by text patterns, which an LLM paraphrasing the whole reply would break;
(iii)~turns resolved by the engine itself (slot read-back, conversation guard) never reach the application in either
arm, so arm~A calls the LLM in $58\%$ of caller turns rather than $100\%$; (iv)~even at arm~A's rate the LLM cost is
small next to the voice price. No English run was done.

\textbf{What this shows and what it does not.} With the hierarchy, the LLM was called in $0.7\%$ of caller turns
instead of $58\%$, with no significant change in task success at $N=92$ per arm; the $95\%$ interval of the
difference ($-4.4$ to $+15.1$ points by the judge) does not establish equivalence. Turn latency fell by $0.59$~s at the
median, but turns that did not call the LLM were also slower in arm~A ($1.49$ vs.\ $0.97$~s at the median; not
bootstrapped), so part of the difference is not the LLM call itself.

\section{Turn-boundary control on human speech}\label{sec:turns}

The second half of the thesis is turn-boundary control. Two public benchmarks with human-recorded speech measure it:
\texttt{eot-bench} (end-of-turn decisions on real pauses) and Full-Duplex-Bench v1.0 (pauses, backchannels, smooth
turn-taking and interruptions). In both, Ermis Voice was run in real time through an $8\text{ kHz}$ $\mu$-law adapter
(Section~\ref{sec:method}). Each comparison carries a validity statement next to the result.

\subsection{End-of-turn detection on human speech (\texttt{eot-bench})}

\begin{table}[t]
\centering\footnotesize
\setlength{\tabcolsep}{4pt}
\caption{End-of-turn detection on real human speech (\texttt{eot-bench}~\cite{eotbench}, $400$ Portuguese turns and
$400$ English turns): silence latency required to keep false cut-offs at $\le 5\%$ and $\le 10\%$ of mid-turn pauses,
plus raw engine false cut-off rate and median response latency (p50, reported only for the Turin runs). Published detector numbers are from the official
benchmark repository on $16\text{ kHz}$ audio; Ermis Voice rows are measured end-to-end through the public session API
over $8\text{ kHz}$ $\mu$-law telephone audio on engine \texttt{0.5.3} on the Xeon machine, and on engine \texttt{0.5.4} in the production configuration on Turin.}
\label{tab:eot}
\begin{tabular}{lrrrrrr}
\toprule
 & \multicolumn{3}{c}{Portuguese ($N=400$)} & \multicolumn{3}{c}{English ($N=400$)} \\
\cmidrule(lr){2-4}\cmidrule(lr){5-7}
System / Configuration & @5\% & @10\% & Raw cut / p50 & @5\% & @10\% & Raw cut / p50 \\
\midrule
VAD silence baseline (16 kHz) & 1000 ms & 800 ms & --- & 1600 ms & 1000 ms & --- \\
Smart Turn v3.2~\cite{smartturn} standalone (16 kHz) & 836 ms & 668 ms & --- & 1051 ms & 739 ms & --- \\
Deepgram Flux (16 kHz) & 766 ms & 571 ms & --- & 1151 ms & 548 ms & --- \\
Soniox (16 kHz) & 702 ms & 453 ms & --- & 647 ms & 512 ms & --- \\
LiveKit turn detector~\cite{livekitturn} v1 (16 kHz) & 702 ms & 482 ms & --- & 543 ms & 295 ms & --- \\
OpenAI GPT Realtime 2 (16 kHz) & 888 ms & 749 ms & --- & 1143 ms & 824 ms & --- \\
\midrule
\multicolumn{7}{l}{\emph{Ermis Voice (8 kHz $\mu$-law telephone channel, public session API, CPU)}} \\
Rel.\ \texttt{0.4.8} (\opt{profile="latency"})\textsuperscript{a} & 927 ms & 795 ms & 14.0\% / --- & n/r & 845 ms & 14.6\% / --- \\
Rel.\ \texttt{0.5.3} (\opt{profile="latency"}) & 925 ms & 815 ms & 11.8\% / --- & 1158 ms & 922 ms & 10.6\% / --- \\
Rel.\ \texttt{0.5.3} (\opt{speculate=False}) & 872 ms & 741 ms & 38.9\% / --- & n/r & 811 ms & 25.7\% / --- \\
Rel.\ \texttt{0.5.3} (\opt{profile="accuracy"})\textsuperscript{a} & 992 ms & 992 ms & 3.5\% / --- & 1301 ms & 965 ms & 10.6\% / --- \\
Rel.\ \texttt{0.5.3} (\opt{silence}, 700 ms)\textsuperscript{a} & 991 ms & 991 ms & 1.9\% / --- & 1734 ms & 954 ms & 9.6\% / --- \\
Rel.\ \texttt{0.5.3} English (\opt{latency})\textsuperscript{a} & --- & --- & --- & n/r & 781 ms & 21.5\% / --- \\
Rel.\ \texttt{0.5.3} English + Zipformer (\opt{balanced})\textsuperscript{a} & --- & --- & --- & n/r & 897 ms & 12.2\% / 842 ms \\
Rel.\ \texttt{0.5.3} English + Zipformer (\opt{latency})\textsuperscript{a} & --- & --- & --- & n/r & 796 ms & 17.6\% / 625 ms \\
Rel.\ \texttt{0.5.3} English + Zipformer (\opt{accuracy})\textsuperscript{a} & --- & --- & --- & n/r & 966 ms & 11.4\% / 1022 ms \\
\midrule
\multicolumn{7}{l}{\emph{Ermis Voice \texttt{0.5.4}, production configuration, dedicated 16-vCPU AMD EPYC Turin (8 kHz $\mu$-law, CPU)}} \\
Turin \texttt{0.5.4} (\opt{profile="latency"})\textsuperscript{b} & 915 ms & 745 ms & 45.0\% / 341 ms & n/r & 831 ms & 28.1\% / 341 ms \\
Turin \texttt{0.5.4} (\opt{profile="balanced"})\textsuperscript{b} & 932 ms & 722 ms & 17.8\% / 561 ms & n/r & 820 ms & 18.5\% / 521 ms \\
Turin \texttt{0.5.4} (\opt{profile="accuracy"})\textsuperscript{b} & 937 ms & 819 ms & 12.1\% / 701 ms & n/r & 888 ms & 13.0\% / 681 ms \\
\bottomrule
\end{tabular}
\\[3pt]
{\scriptsize \textsuperscript{a}English columns use \opt{language="en-US"} (Portuguese columns and unmarked Xeon rows use the default config). \textsuperscript{b}Turin \texttt{0.5.4} production config ($6$ concurrent sessions, $400$ turns/cell; p50 = median decision latency; English uses \opt{en-US} recognisers). Raw cut = fraction of $578$ PT / $615$ EN mid-turn pauses closed; ``n/r'' = not reached ($\le 5\%$ unfeasible). Published detectors ran offline on $16\text{ kHz}$ audio vs.\ real-time $8\text{ kHz}$ $\mu$-law for Ermis; @5\%/@10\% points are tuned on the $400$ turns (intervals and held-out calibration in Table~\ref{tab:eot-ci}). TurnBench~\cite{turnbench} omitted due to non-commercial licence.}
\end{table}

\textbf{How the operating points were obtained.} The @5\% and @10\% columns come from the benchmark's silence policy
(a decision threshold, an action delay and a timeout applied to each detector's turn-end decisions), swept with the
official \texttt{eot-bench} metric definitions; our vectorised reimplementation reproduces every published and Ermis
Voice number in Table~\ref{tab:eot}. As for the published detectors, the policy is tuned on the same $400$ turns that
are reported. To measure how optimistic this is, we repeated the tuning on a random half of the turns and evaluated it
on the other half ($200$ stratified 50/50 splits), and computed turn-level bootstrap intervals ($2{,}000$ resamples,
policy re-tuned in each). Held-out latency is unchanged on average (within $\pm 26\text{ ms}$ of post-hoc for every row),
but the achieved false cut-off rate only meets the budget on average: at the 5\% budget it ranges up to
$8.5\text{--}10\%$ across splits (e.g.\ $5.0\%$ [$2.4$--$8.5$] for \texttt{0.5.3} \opt{profile="latency"} in
Portuguese), \textbf{and the same holds for the published detectors.}

Latency intervals in Portuguese are about $\pm 90\text{ ms}$ at 5\% and $\pm 15\text{ ms}$ at 10\% for the Xeon
\opt{latency}, \opt{accuracy} and \opt{silence} rows ($\pm 40\text{--}80\text{ ms}$ with \opt{speculate=False};
$\pm 85\text{--}130\text{ ms}$ at 5\% and $\pm 15\text{--}80\text{ ms}$ at 10\% on Turin)
(Table~\ref{tab:eot-ci}). With \opt{speculate=False}, Ermis Voice and OpenAI GPT Realtime 2 have overlapping intervals
in Portuguese; Soniox and the LiveKit turn detector are lower than every Ermis Voice configuration at 10\%. The ``raw''
column is what a client obtains by default without post-hoc policy tuning (the action delay is not necessarily a public
SDK option), and published detectors were evaluated offline on $16\text{ kHz}$ audio rather than real-time
$8\text{ kHz}$ $\mu$-law.

\begin{table}[t]
\centering\footnotesize
\setlength{\tabcolsep}{3pt}
\caption{\texttt{eot-bench}: post-hoc operating points with turn-level bootstrap 95\% intervals, held-out calibration
(200 stratified 50/50 splits; mean [2.5--97.5 percentile] of the false cut-off rate achieved and the latency on the
held-out half) and raw false cut-off rate (pauses closed over pauses, with a turn-level bootstrap 95\% interval, $2{,}000$ resamples). Latency in ms; $\downarrow$ lower is better; bold: best per column.}
\label{tab:eot-ci}
\resizebox{\linewidth}{!}{%
\begin{tabular}{llrrrr}
\toprule
System / Configuration & Lang. & Post-hoc @5\% [95\% CI] $\downarrow$ & Held-out @5\%: FCR / lat.\ $\downarrow$ & Post-hoc @10\% [95\% CI] $\downarrow$ & Raw cut [95\% CI] $\downarrow$ \\
\midrule
Ermis Voice \texttt{0.5.3} \opt{latency} & PT & 925 [810--1000] & 5.0\% [2.4--8.5] / 915 & 815 [803--827] & 11.8\% [9.4--14.3] \\
Ermis Voice \texttt{0.5.3} \opt{latency} & EN & 1158 [937--1245]$^\dagger$ & 6.1\% [3.9--10.1] / 1092$^\dagger$ & 922 [797--1027] & 10.6\% [7.8--13.5] \\
Ermis Voice \texttt{0.5.3} \opt{speculate=False} & PT & 872 [822--1000] & 4.8\% [2.8--9.5] / 906 & 741 [653--787] & 38.9\% [34.9--42.9] \\
Ermis Voice \texttt{0.5.3} \opt{accuracy} & PT & 992 [986--1324] & \textbf{4.2\%} [1.2--6.0] / 1010 & 992 [985--997] & 3.5\% [2.1--4.9] \\
Ermis Voice \texttt{0.5.3} \opt{silence} 700 ms & PT & 991 [984--1465] & \textbf{4.2\%} [0.6--6.0] / 1016 & 991 [983--997] & \textbf{1.9\%} [0.9--3.0] \\
Turin \texttt{0.5.4} \opt{latency} & PT & 915 [828--1000] & 5.0\% [2.4--7.9] / 931 & 745 [666--829] & 45.0\% [40.5--49.5] \\
Turin \texttt{0.5.4} \opt{balanced} & PT & 932 [805--1060] & 4.8\% [2.3--9.4] / 942 & 722 [702--813] & 17.8\% [14.3--21.2] \\
Turin \texttt{0.5.4} \opt{accuracy} & PT & 937 [822--1014] & 4.8\% [2.4--9.5] / 934 & 819 [802--835] & 12.1\% [9.5--14.9] \\
Turin \texttt{0.5.4} \opt{latency} & EN & n/r$^\ddagger$ & n/r$^\ddagger$ & 831 [678--1067] & 28.1\% [23.4--32.7] \\
Turin \texttt{0.5.4} \opt{balanced} & EN & n/r$^\ddagger$ & n/r$^\ddagger$ & 820 [699--1079] & 18.5\% [14.1--23.6] \\
Turin \texttt{0.5.4} \opt{accuracy} & EN & n/r$^\ddagger$ & n/r$^\ddagger$ & 888 [795--970] & 13.0\% [9.6--16.8] \\
OpenAI GPT Realtime 2 (16 kHz) & PT & 888 [811--1000] & 4.8\% [2.8--8.8] / 908 & 749 [649--765] & --- \\
Soniox (16 kHz) & PT & \textbf{702} [531--863] & 4.8\% [1.9--8.0] / 721 & \textbf{453} [428--571] & --- \\
LiveKit turn detector v1 (16 kHz) & PT & \textbf{702} [596--804] & 6.1\% [3.0--10.3] / \textbf{694} & 482 [416--566] & --- \\
\bottomrule
\end{tabular}}
\\[3pt]
{\footnotesize $^\dagger$No policy reaches $\le 5\%$ in 29\% of bootstrap resamples and 22\% of calibration halves;
the interval is over the resamples where one exists. $^\ddagger$Turin rows: engine \texttt{0.5.4}, production configuration, $400$ turns per language; in English no policy reaches $\le 5\%$ on the full set, nor in $87\text{--}97\%$ of resamples; held-out calibration finds one in only $3\text{--}13\%$ of halves, where the achieved rate is $10\text{--}12\%$. }
\end{table}

With those caveats, Table~\ref{tab:eot} shows:
\begin{enumerate}
  \item \textbf{A statistical tie with one commercial detector, not a win.} On \texttt{eot-bench}~\cite{eotbench}, with early-turn speculation off (\opt{early\_turn.speculate=False}), the
        Portuguese operating points ($872\text{ ms}$ at $\le 5\%$, $741\text{ ms}$ at $\le 10\%$) are within
        $8\text{--}16\text{ ms}$ of OpenAI GPT Realtime 2 ($888$ and $749\text{ ms}$); this configuration has a $38.9\%$
        raw false cut-off rate without the policy. In English the \opt{latency} profile reaches $\le 10\%$ at
        $922\text{ ms}$ and the English configuration at $781\text{ ms}$, versus $824\text{ ms}$ for GPT Realtime 2.
        In Portuguese the bootstrap intervals with GPT Realtime 2 overlap almost entirely ($872$ [$822$--$1000$] vs.\
        $888$ [$811$--$1000$] at 5\%; $741$ [$653$--$787$] vs.\ $749$ [$649$--$765$] at 10\%). Soniox and the LiveKit
        turn detector are lower than every Ermis Voice configuration at 10\% in Portuguese (upper bounds $\le 571$ vs.\
        lower bounds $\ge 653\text{ ms}$).
  \item \textbf{Why English differs from Portuguese, and why the 5\% point is fragile.} Three factors separate
        English from Portuguese in Table~\ref{tab:eot}. First, the English pause distribution in \texttt{eot-bench}
        ($615$ mid-turn pauses) is intrinsically harder to hold open at $\le 5\%$: even the simple VAD baseline needs
        $1600\text{ ms}$ in English versus $1000\text{ ms}$ in Portuguese, and standalone Smart Turn v3.2 rises from
        $836\text{ ms}$ to $1051\text{ ms}$. Second, because an early turn closure is irrevocable, no post-hoc silence
        policy can reach $\le 5\%$ once more than $5\%$ of pauses have already closed before the policy delay expires
        (not reached, ``n/r''). Third, unlike Portuguese---which uses $8\text{ kHz}$ telephony-tuned recognisers---the
        English pipeline used generic or $16\text{ kHz}$ wideband fast recognisers over $\mu$-law $8\text{ kHz}$,
        producing more fragmented partial transcripts and premature turn-end triggers (consistent with the $51$ phantom
        utterances in Section~\ref{sec:enbattery} and $46.5\%$ interruption rate in Table~\ref{tab:task}). As a
        result, release \texttt{0.4.8}, the \opt{en-US} runs on \texttt{0.5.3}, and all Turin \texttt{0.5.4}
        profiles remain ``n/r'' at @5\% ($11.4\text{--}28.1\%$ raw cut; $87\text{--}97\%$ of Turin resamples
        admit no policy), while \texttt{0.5.3} \opt{profile="latency"} barely reaches $\le 5\%$ on the full set
        ($1158\text{ ms}$, overlapping Deepgram Flux and GPT Realtime 2) but fails in $29\%$ of bootstrap resamples
        and averages $6.1\%$ [$3.9$--$10.1$] on held-out halves. At the $10\%$ budget, by contrast, every English
        configuration finds a stable operating point ($781\text{--}966\text{ ms}$; Turin \texttt{0.5.4} at
        $820\text{--}888\text{ ms}$ vs.\ GPT Realtime 2 at $824\text{ ms}$).
  \item \textbf{Low raw false cut-offs without any policy.} On release \texttt{0.5.3}, \opt{profile="accuracy"} lowers the
        raw Portuguese false cut-off rate from $11.8\%$ ($68/578$ pauses, turn-level bootstrap $95\%$ CI $9.4\text{--}14.3\%$) under
        \opt{profile="latency"} to $3.5\%$ ($20/578$, $2.1\text{--}4.9\%$), and \opt{turn\_detection="silence"}
        ($700\text{ ms}$) to $1.9\%$ ($0.9\text{--}3.0\%$), at the cost of slower turn ends (raw p50 $1.10$ and
        $1.82\text{ s}$).
\end{enumerate}

\textbf{Validity statement.} The @5\% and @10\% columns are tuned on the reported turns, for Ermis Voice and for the
published detectors alike. Held-out calibration leaves the latency unchanged but makes the achieved false cut-off rate
exceed the budget in a large share of splits (Table~\ref{tab:eot-ci}); comparisons between systems are made only where
the bootstrap intervals separate. The intervals are marginal, not paired by turn. The raw false cut-off column is not
tuned and is what a client obtains by default.

\begin{figure}[t]
\centering
\includegraphics[width=\textwidth]{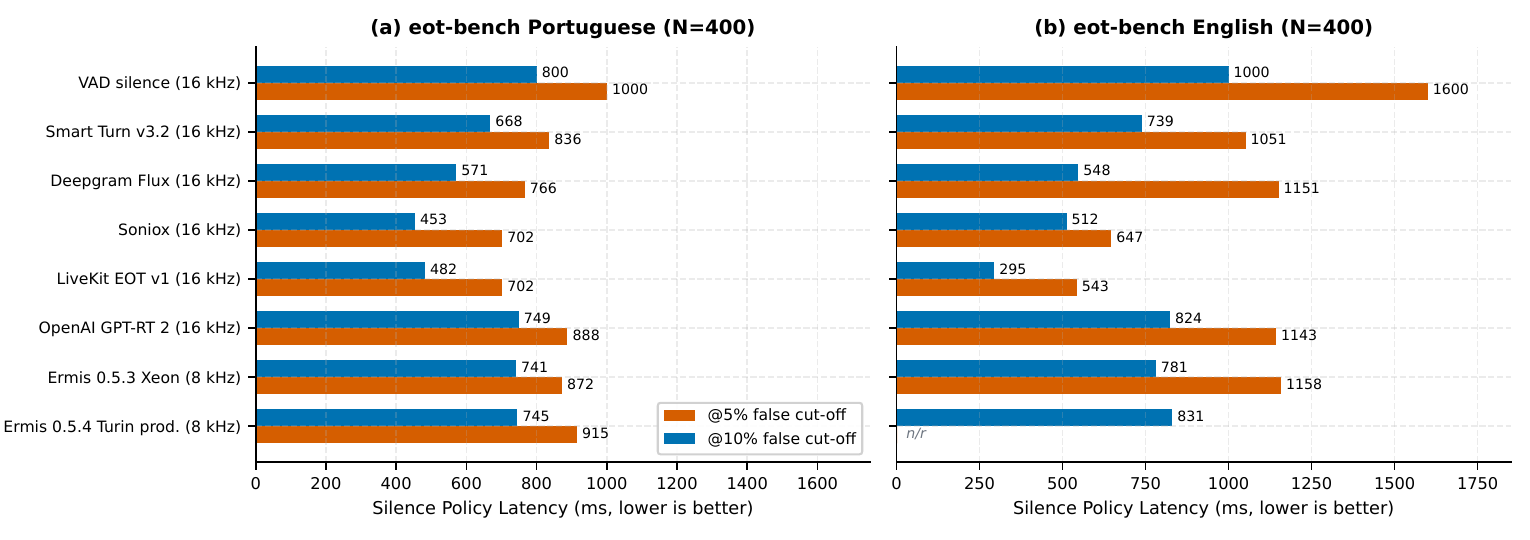}
\caption{\texttt{eot-bench} silence policy latency (Ermis Voice: tuned on the test turns) at $\le 5\%$ and $\le 10\%$ false cut-off rates in
Portuguese ($N=400$, left) and English ($N=400$, right), comparing $16\text{ kHz}$ published detectors against
Ermis Voice over $8\text{ kHz}$ $\mu$-law audio (\texttt{0.5.3} on Xeon; \texttt{0.5.4} production configuration, \opt{profile="latency"}, on Turin).}
\label{fig:eot}
\end{figure}

\subsection{Calibrated latency hides premature closures}\label{sec:eot-trap}

\begin{figure}[t]
\centering
\includegraphics[width=\textwidth]{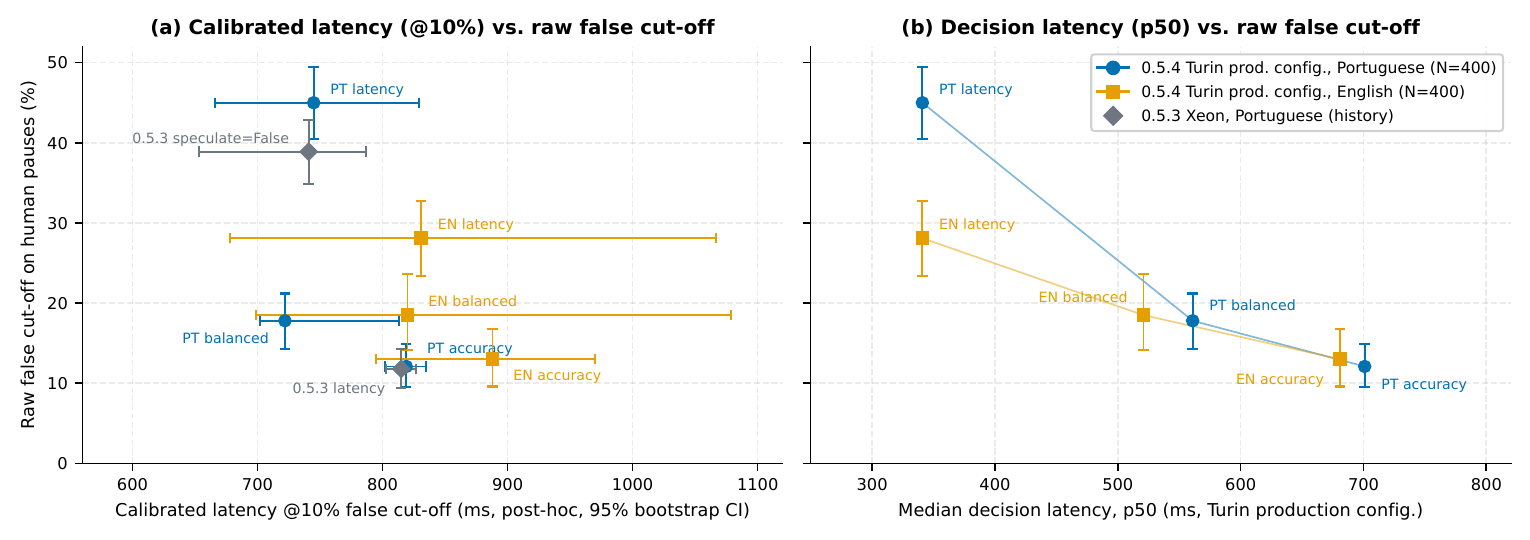}
\caption{Calibrated latency hides premature closures (\texttt{eot-bench}, human speech over $8\text{ kHz}$ $\mu$-law,
$400$ turns per language). Vertical axis: raw false cut-off rate (share of the $578$ Portuguese / $615$ English
mid-turn pauses that closed the turn) with the turn-level bootstrap $95\%$ intervals of Table~\ref{tab:eot-ci} ($2{,}000$ resamples). (a)~Horizontal axis:
post-hoc calibrated latency at $\le 10\%$ false cut-offs with turn-level bootstrap $95\%$ intervals ($2{,}000$
resamples, policy re-tuned in each). (b)~Horizontal axis: median decision latency of the Turin production-configuration
rows (no interval computed). Configurations with nearly the same calibrated latency differ by up to $3.7\times$ in raw
cut-offs, and the fastest decision comes with the most premature closures. Grey: release \texttt{0.5.3} on Xeon
(history).}
\label{fig:eot-trap}
\end{figure}

Tables~\ref{tab:eot} and~\ref{tab:eot-ci} contain an observation that matters for anyone reading a single
end-of-turn number, including ours. Figure~\ref{fig:eot-trap} plots, for each Ermis Voice configuration with a raw
measurement, the calibrated latency against the raw false cut-off rate that a client obtains by default.

\textbf{(a) Calibrated latency and raw cut-offs move apart.} On Turin in the production configuration (Portuguese,
$400$ turns, $578$ mid-turn pauses), the three profiles have close calibrated operating points at $\le 10\%$
(\opt{latency} $745$ [$666$--$829$]~ms, \opt{balanced} $722$ [$702$--$813$], \opt{accuracy} $819$ [$802$--$835$]),
but raw false cut-off rates of $45.0\%$ [$40.5$--$49.5$], $17.8\%$ [$14.3$--$21.2$] and $12.1\%$ [$9.5$--$14.9$],
with median decision latency $341$, $561$ and $701$~ms. The configuration that decides fastest closes the turn on about
$2.5\times$ as many human pauses as \opt{balanced}. English shows the same ordering ($28.1\%$, $18.5\%$ and $13.0\%$
at decision p50 $341$, $521$ and $681$~ms; $615$ pauses). The release history has the same pattern: on
\texttt{0.5.3}, turning early-turn speculation off (\opt{speculate=False}) improved both calibrated points (@5\%:
$925\to872$~ms; @10\%: $815\to741$~ms) while the raw rate rose from $11.8\%$ [$9.4$--$14.3$] to $38.9\%$
[$34.9$--$42.9$]. The calibrated columns assume the benchmark's silence policy (with its action delay) on top of the
engine, which a client does not necessarily have; the raw column is what it gets.

\textbf{(b) Simulated callers do not reveal it.} On the simulated battery of Section~\ref{sec:stt-modes}, the same
profiles tie in task success (McNemar $p\ge0.45$, $92$ paired calls per arm) and \opt{latency} is $0.17$~s faster at
the median. The synthetic callers rarely pause in the middle of an utterance, whereas human callers hesitate, for
example while dictating an ID or an address; the battery therefore under-measures premature closures, and the
difference appears only on human speech. For this reason the production default moved from \opt{latency} to
\opt{balanced}.

\textbf{Implication.} A single benchmark number, calibrated or raw, can mislead about turn-boundary quality: a
calibrated point says how fast a detector can be under a tuned policy, not how often the deployed configuration cuts
the caller off. We therefore report calibrated latency, raw false cut-offs and decision latency side by side, and check
profile changes on human speech as well as on simulated calls. This is an observation on our own configurations; we
make no claim about the internals of other systems.

\subsection{Full-Duplex-Bench v1.0: turn-taking vs.\ GPU full-duplex models}
Table~\ref{tab:fdb} reports turn-taking behaviour only on \texttt{Full-Duplex-Bench} v1.0~\cite{lin2025fdb}, across all
$592$ samples ($137$ pause handling, $55$ backchannel, $200$ smooth turn-taking, $200$ user interruption) over an
$8\text{ kHz}$ $\mu$-law telephone channel on the Xeon machine, alongside published wideband GPU/TPU figures. Smooth
turn-taking and user interruption are read as timing measures (whether the agent starts speaking inside the benchmark
window), with the customer's LLM set to a fast cloud model (\texttt{Gemini 2.5 Flash}~\cite{gemini25flash}) as in production.
Pause handling and backchannel do not call the LLM (the reply is fixed), so they do not depend on it.
For reference we also run an open-source CPU cascade (VAD with a $550\text{ ms}$ silence threshold, the same recogniser,
LLM and synthesiser) on the same audio.
\textbf{Task outcomes are out of scope.} The benchmark's prompts are open-ended questions without a domain script,
\opt{custom\_intents} or \opt{expect\_slot}, so Layers~1 (conversation guards) and~2 (Ermis Decide) rarely act and the
relevance of the replies mostly measures the LLM, not the voice layer; we therefore omit the content score.
With a fast LLM ($\approx 0.7\text{ s}$ per reply) the waiting phrase, which starts at $800\text{ ms}$, rarely fires.
Each Ermis Voice task was run on a freshly restarted stack, because the English \texttt{0.5.3} engine returned empty
transcripts after the pause and backchannel tasks when they ran in the same process.

\begin{table}[t]
\centering\footnotesize
\setlength{\tabcolsep}{4pt}
\caption{Full-Duplex-Bench v1.0~\cite{lin2025fdb} (turn-taking metrics only). Published wideband ($16\text{--}24\text{ kHz}$)
GPU/TPU numbers from~\cite{lin2025fdb,roy2026personaplex,zhang2026lws} (GPT-Realtime reported to two decimals) vs.\
Ermis Voice and an open-source cascade on CPU over an $8\text{ kHz}$ $\mu$-law telephone channel, both with
\texttt{Gemini 2.5 Flash} as the LLM (smooth turn and interruption; pause and backchannel do not call the LLM). TOR:
Takeover Rate ($\downarrow$ lower is better for Pause Handling and Backchannel; $\uparrow$ higher is better for Smooth
Turn-Taking and User Interruption). One run per row. Bold: best per column.}
\label{tab:fdb}
\begin{tabular}{llrrrr}
\toprule
 & & Pause & Backch. & Smooth turn & User interruption \\
System & Hardware / Audio & TOR $\downarrow$ & TOR $\downarrow$ & TOR $\uparrow$ & TOR $\uparrow$ \\
\midrule
dGSLM~\cite{nguyen2023dgslm} & GPU / 16 kHz & .934 & .691 & .975 & .917 \\
Moshi~\cite{defossez2024moshi} & GPU / 24 kHz & .985 & 1.000 & .941 & \textbf{1.000} \\
Freeze-Omni~\cite{wang2024freezeomni} & GPU / 16 kHz & .642 & .636 & .336 & .867 \\
PersonaPlex~\cite{roy2026personaplex} & GPU / 24 kHz & .584 & .327 & .992 & \textbf{1.000} \\
Gemini Live (2.0 flash)~\cite{lin2025fdb} & Cloud TPU / 16 kHz & .255 & .091 & .655 & .891 \\
GPT-Realtime~\cite{zhang2026lws} & Cloud GPU / 24 kHz & \textbf{.01} & \textbf{.00} & \textbf{1.00} & .97 \\
\midrule
Ermis Voice, waiting phrases on & CPU / 8 kHz $\mu$-law & .234 & .018 & .955 & \textbf{1.000} \\
Ermis Voice, waiting phrases off & CPU / 8 kHz $\mu$-law & .234$^a$ & .018$^a$ & .930 & .990 \\
Open-source CPU cascade$^b$ & CPU / 8 kHz $\mu$-law & .036 & \textbf{.000} & .995 & .915 \\
\bottomrule
\end{tabular}
\\[3pt]
{\footnotesize $^a$Pause and backchannel do not involve the waiting phrase or the LLM; values from the run with waiting
phrases on. $^b$Simulated on an offline timeline from the same audio (VAD $550\text{ ms}$, fixed reply on pause and
backchannel); Ermis Voice runs in real time through the engine, so the pause and backchannel rates of the two are not
measured the same way and are not compared.}
\end{table}

Table~\ref{tab:fdb} shows three main points:
\begin{enumerate}
  \item \textbf{Fewer false takeovers than open GPU full-duplex models.} The open end-to-end models (dGSLM, Moshi,
        Freeze-Omni, PersonaPlex)~\cite{lin2025fdb,roy2026personaplex} take the turn on $58.4\text{--}98.5\%$ of mid-sentence
        pauses and $32.7\text{--}100\%$ of backchannels; Ermis Voice does so on $23.4\%$ of pauses ($32/137$, $95\%$
        Wilson CI $17.1\text{--}31.1\%$) and on
        $1/55$ backchannels ($1.8\%$, $95\%$ Wilson CI $0.3\text{--}9.6\%$). Cloud systems do better here:
        GPT-Realtime reaches $0.01$ and $0.00$.
  \item \textbf{Timely turns and interruption handling with a fast LLM.} Ermis Voice starts speaking inside the
        window on $191/200$ smooth turns ($0.955$, $95\%$ Wilson CI $0.917\text{--}0.976$) and yields to the caller on
        $200/200$ interruptions; without waiting phrases the rates are $0.930$ and $0.990$, within the run-to-run noise
        we expect from a single run, because with a fast LLM the waiting phrase rarely fires. The open cascade with the
        same LLM reaches $0.995$ on smooth turns and $0.915$ ($183/200$, $0.868\text{--}0.946$) on interruptions, so the
        stack does not win on smooth turns; it handles interruptions better than the cascade.
  \item \textbf{Scope: FDB v1.0 does not measure Layers~1 and~2.} Because the benchmark evaluates open-ended dialogue
        without domain intents, vocabulary, or expected slots, it isolates only end-of-turn detection and barge-in;
        turn savings and transactional accuracy of Layers~1 and~2 are measured in the telephone battery
        (Section~\ref{sec:ptbattery}) and the Decide vs.\ LLM study (Section~\ref{sec:decide-llm}). Production turn
        latency ($0.36\text{ s}$ median without an LLM, Section~\ref{sec:prod}) is reported under its own metric.
\end{enumerate}

\begin{figure}[t]
\centering
\includegraphics[width=0.62\textwidth]{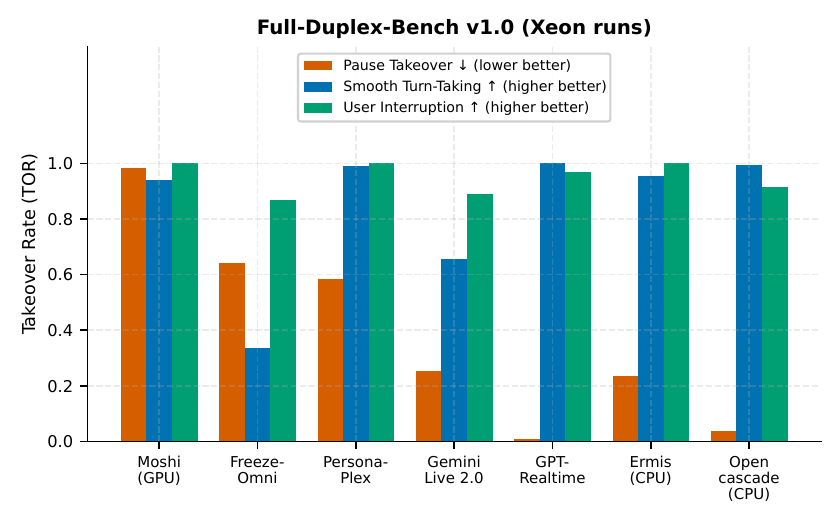}
\caption{\texttt{Full-Duplex-Bench} v1.0 Takeover Rate across Pause ($\downarrow$), Smooth Turn-Taking ($\uparrow$)
and User Interruption ($\uparrow$); Ermis Voice and the open CPU cascade over $8\text{ kHz}$ $\mu$-law (Xeon runs,
\texttt{Gemini 2.5 Flash} as the LLM; the cascade's pause rate is measured on an offline timeline), others as published
(Table~\ref{tab:fdb}).}
\label{fig:fdb_tor}
\end{figure}

\section{Parameter studies on public SDK options}\label{sec:params}

The parameter evidence for the current engine is the transcription-modes study below (Turin).

\subsection{Transcription modes in the call pipeline}\label{sec:stt-modes}

Ermis Voice runs two recognisers on each caller turn: Listen Flash (fast, streaming) and Listen Pro (precise, the
production service). The \opt{profile} option sets when the precise reading is requested and how long the engine
waits for it ($800\text{ ms}$ cap in \opt{profile="latency"}); after the cap the turn goes on with the fast text. To
measure this trade-off in the production configuration we ran the battery of Section~\ref{sec:method} on an isolated
$16$-vCPU AMD EPYC Turin test machine: the three production profiles and two forced arms that use only one recogniser,
$92$ paired calls per arm ($4$ agents $\times$ $8$ personas
$\times$ $3$ channels, seed $0$, $3$ concurrent calls), scored by an LLM judge and by the task rule.
Table~\ref{tab:stt-modes} reports the results.

\begin{table}[t]
\centering\scriptsize
\setlength{\tabcolsep}{3pt}
\caption{Transcription modes in the call pipeline, production configuration ($92$ paired PT-BR calls per arm, Turin,
seed $0$). Success with $95\%$ Wilson intervals; perceived latency at the caller with $95\%$ bootstrap interval for the
p50; ``Text source'' is the share of caller turns answered on fast / precise text; ``Timeout'' is the share of
precise-reading waits that hit the cap; precise p50 / p90 is the latency of the precise reading.}
\label{tab:stt-modes}
\begin{tabular}{lrrrrrrr}
\toprule
 & \multicolumn{2}{c}{Success (\%)} & \multicolumn{2}{c}{Perceived latency (ms)} & Text source & & Precise \\
\cmidrule(lr){2-3}\cmidrule(lr){4-5}
Arm & Judge [95\% CI] & Rule & p50 [95\% CI] & p95 & fast / precise & Timeout & p50 / p90 \\
\midrule
\opt{latency} (default then) & 60.9 [50.7, 70.2] & 72.8 & 821 [784, 851] & 4577 & 55\% / 34\% & 2.6\% (6/232) & 217 / 332 \\
\opt{balanced} & 62.0 [51.7, 71.2] & 71.7 & 987 [952, 1036] & 4182 & --- / 89\% & 3.1\% (1/32) & 233 / 372 \\
\opt{accuracy} & \textbf{64.1} [53.9, 73.2] & \textbf{76.1} & 1092 [1018, 1216] & 4612 & --- / 89\% & 0\% (0/32) & 242 / 379 \\
Fast only & 63.0 [52.8, 72.2] & 73.9 & \textbf{712} [677, 755] & 4300 & 87\% / --- & --- & --- \\
Precise only & 59.8 [49.6, 69.2] & 75.0 & 1094 [1063, 1147] & 4523 & --- / 90\% & 0\% (0/257) & 321 / 553 \\
\bottomrule
\end{tabular}
\\[3pt]
{\footnotesize Exact two-sided McNemar on paired calls: no success difference among the five arms is
significant ($p\ge0.45$). Median latency vs.\ \opt{balanced} (bootstrap): \opt{latency} $-166$ ms [$-214$, $-125$],
fast only $-275$ ms, \opt{accuracy} $+105$ ms, precise only $+107$ ms.}
\end{table}

\textbf{Finding: two pieces of evidence on the profile.} (a)~\emph{Simulated calls.} With the current recognisers, the
transcription profiles no longer differ significantly in task success (judge $59.8\text{--}64.1\%$, McNemar $p\ge0.45$
for every pair; one seed, $92$ calls per arm), and \opt{latency} is about $0.17\text{ s}$ faster at the median than
\opt{balanced} ($-166$ ms, $95\%$ CI $-214$ to $-125$). The precise reading arrives within
the $800\text{ ms}$ cap in about $97\%$ of requests (precise p50 $0.22\text{--}0.32\text{ s}$). (b)~\emph{Human speech.}
On \texttt{eot-bench} on the same Turin machine in the production configuration (Table~\ref{tab:eot}, engine
\texttt{0.5.4}, $400$ Portuguese turns), the raw false cut-off rate is $45.0\%$ under \opt{latency}, $17.8\%$ under
\opt{balanced} and $12.1\%$ under \opt{accuracy} (intervals in Table~\ref{tab:eot-ci}), with median decision latency
$341$, $561$ and $701$~ms.

\textbf{Why the two differ.} The battery's synthetic callers rarely pause in the middle of an utterance, whereas human
speech has hesitations, for example while dictating an ID or an address; the battery therefore under-measures premature
turn closure. The end-of-turn policy of \opt{latency} (a fast end of turn plus closing on text that already reads as
complete) saves about $0.2\text{ s}$ but closes the turn on human pauses about $2.5\times$ as often as \opt{balanced}
(Section~\ref{sec:eot-trap}).

\textbf{Default profile.} After these measurements the production default was changed to \opt{balanced}; the runs in
this report that used \opt{latency} did so because it was the default at the time. \opt{latency} remains an option for
short-answer flows (menus, IVR) on good lines.

\textbf{How dual routing works on simple turns.} In a transactional call, only a minority of turns carry high lexical
or numeric entropy (tax IDs, appointment times, monetary amounts, proper names). When the application flags a critical
field via \opt{expect\_slot} or \opt{expect\_precise}, the engine waits for the higher-precision reading before
validating the slot; when the caller merely confirms a closed choice, the fast path responds without extra delay. In
the \opt{latency} arm, $55\%$ of caller turns complete on the fast text and $34\%$ on the precise one
(Table~\ref{tab:stt-modes}). On this battery, however, the forced single-recogniser arms reach the same success, so the
benefit of dual routing is not demonstrated here beyond keeping the precise reading available for flagged fields.

\section{Customer sentiment}\label{sec:sentiment}

Since engine 0.5.4, Ermis Decide can also label each customer utterance as \texttt{negative}, \texttt{neutral} or
\texttt{positive}. The label is read from the customer's text (with the agent's last utterance as context) by a
text classifier in the same Layer~2 evaluation as the intent decision, so it adds no extra round trip. The
feature is off by default (\opt{sentiment.enabled}); Ermis only observes and signals, and what to do with the label is
left to the customer's application. \opt{sentiment.sensitivity} sets the probability a \texttt{negative} or
\texttt{positive} label must reach: \texttt{conservative} ($0.9$), \texttt{balanced} ($0.7$, default) or
\texttt{sensitive} ($0.3$); an explicit \opt{min\_probability} overrides it. When the label cannot be read, the field is
null rather than an invented neutral.

\begin{figure}[t]
\centering
\includegraphics[width=0.82\linewidth]{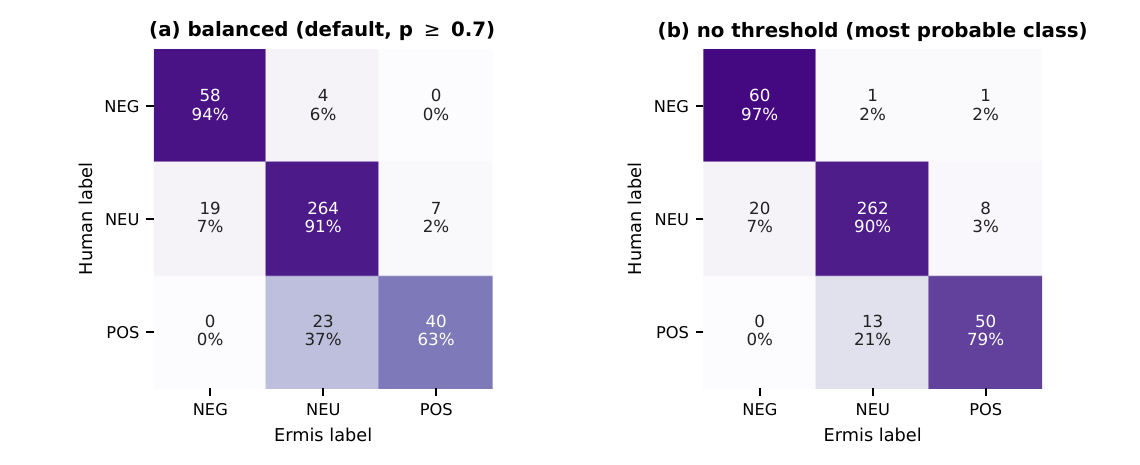}
\caption{Customer sentiment: human label (rows) versus Ermis label (columns) on the $415$ released utterances; counts
and row-normalized percentages. (a)~Default \texttt{balanced} sensitivity; (b)~most probable class, no threshold.}
\label{fig:sentiment-cm}
\end{figure}

\textbf{Evaluation.} We compared the classifier with one human annotator on $415$ Brazilian Portuguese customer
utterances, all synthetic or hand-written: $290$ turns from the simulated-call battery, $65$ lines from synthetic call
scripts and $60$ hand-written hard cases (irony, polite complaints, formal thanks); the annotator labelled $62$ as
negative, $290$ as neutral and $63$ as positive. With the default \texttt{balanced} setting the classifier reaches
accuracy $0.87$ and Cohen's $\kappa=0.73$, with precision $0.75$ and recall $0.94$ on \texttt{negative} and precision
$0.85$ and recall $0.63$ on \texttt{positive}; taking the most probable class without a threshold gives accuracy
$0.90$ and $\kappa=0.79$ (recall $0.97$ on \texttt{negative}, $0.79$ on \texttt{positive}). Bootstrap $95\%$ intervals
over utterances ($2{,}000$ resamples): accuracy $0.84\text{--}0.91$ and $\kappa$ $0.65\text{--}0.80$ with the threshold,
$0.87\text{--}0.93$ and $0.73\text{--}0.85$ without it. The expected calibration error of the top-class probability is
$0.06$ ($10$ bins). There is a single human annotator, so annotator variability is not measured. Figure~\ref{fig:sentiment-cm}
shows both confusion matrices: the threshold mainly turns positive utterances into neutral, and almost all errors are
between a polar class and neutral, never negative against positive. For reference, the same annotator agreed with the
consensus label of a panel of three LLM judges at $\kappa=0.67$; the paired bootstrap difference (classifier minus
panel) is $+0.05$ ($95\%$ CI $0.01\text{--}0.10$). The $415$ utterances, both labels and the class probabilities are released with the
benchmark\footnote{\url{https://github.com/Ermisai/ermis-voice-bench/tree/main/datasets/sentimento-ptbr} (CC BY 4.0).}.

\section{Capacity, production latency and compute cost on commodity CPUs}\label{sec:cost}

The cost profile of Ermis Voice follows from two architectural choices: the voice layer runs entirely on commodity
server CPUs, and the three-layer hierarchy answers $99.3\%$ of caller turns without the customer's LLM
(Section~\ref{sec:decide-llm}). This section reports what one machine sustains (reference capacity: $24$ Flash or $12$
Pro concurrent calls on a dedicated $16\text{-vCPU}$ Turin VM, Section~\ref{sec:turin-ref}), how the deployed service
behaves under load (Section~\ref{sec:prod}), and the resulting compute cost of the voice layer,
$\text{US\$ }0.0002\text{--}0.0014/\text{min}$, next to the list price (Section~\ref{sec:costscope}). Exploratory
higher-packing runs, other cloud CPUs, the cost derivations and published prices of commercial platforms are in
Appendix~\ref{app:econ}.

\textbf{Scope of ``CPU-only''.} In all capacity runs, voice activity detection, echo handling, turn detection, speech
recognition and voice synthesis run on the CPU of the machine under test. Two components are \emph{not} counted in that
CPU: (i)~the intent and slot decision of Ermis Decide (Layer~2), which in the high-packing runs ran as
a separate service (Appendix~\ref{sec:explore}), and (ii)~the customer's own agent or LLM (Layer~3), which is always outside Ermis Voice. The
standardized Turin sweep used a rule-based Layer~2 on the same machine. The \texttt{eot-bench} runs on Turin use the
production configuration, with Ermis Decide as a separate service (Table~\ref{tab:eot}).

\subsection{Reference capacity: standardized full-stack sweep on dedicated AMD EPYC Turin}\label{sec:turin-ref}

\begin{table}[t]
\centering\footnotesize
\setlength{\tabcolsep}{4pt}
\caption{Standardized full-stack concurrent calls on an isolated, dedicated $16\text{-vCPU}$ / $30\text{ GB}$ RAM AMD EPYC
9J45 (Turin) VM running \emph{both} the Ermis Voice platform (release \texttt{0.5.3}, rule-based Layer~2 on the same VM)
and the simulated callers ($4$ turns/call, real-time $8\text{ kHz}$ $\mu$-law streaming), Flash and Pro voice tiers.
``Calls ok'' means the session ended without error; it does not measure task completion. E2E is measured by the load
generator from the moment the caller's turn is closed to the first agent audio; it excludes the end-of-speech silence
used for endpointing and is therefore \emph{not} caller-perceived latency (see Section~\ref{sec:prod} for that).}
\label{tab:capacity}
\begin{tabular}{lrrrrrrr}
\toprule
Profile & Conc. & Calls ok & Turns ok & E2E p50 & E2E p95 & TTS 1st p50 & CPU (vCPU) \\
\midrule
Flash &  1 &  1/1  (100\%) &   4/4   &  230.5 ms &  232.8 ms &  55.7 ms &  0.32 \\
Flash &  4 &  4/4  (100\%) &  16/16  &  213.7 ms &  288.5 ms &  59.1 ms &  1.05 \\
Flash &  8 &  8/8  (100\%) &  32/32  &  245.5 ms &  307.1 ms &  54.3 ms &  2.19 \\
Flash & 12 & 12/12 (100\%) &  48/48  &  269.1 ms &  357.5 ms &  59.8 ms &  3.57 \\
Flash & 16 & 16/16 (100\%) &  64/64  &  316.2 ms &  568.9 ms &  69.7 ms &  5.13 \\
Flash & 20 & 20/20 (100\%) &  80/80  &  323.7 ms &  545.4 ms &  71.1 ms &  6.44 \\
Flash & 24 & 24/24 (100\%) &  96/96  &  683.4 ms & 1179.1 ms & 156.9 ms & 10.64 \\
Flash & 28 & 24/28  (86\%) & 108/112 &  831.0 ms & 3002.5 ms & 207.8 ms &  9.20 \\
Flash & 32 & 23/32  (72\%) & 117/128 & 1404.2 ms & 4215.3 ms & 476.3 ms &  8.83 \\
\midrule
Pro &  1 &  1/1  (100\%) &   4/4   &  306.8 ms &  307.5 ms & 123.5 ms &  0.46 \\
Pro &  4 &  4/4  (100\%) &  16/16  &  302.2 ms &  362.4 ms & 121.6 ms &  1.53 \\
Pro &  8 &  8/8  (100\%) &  32/32  &  340.6 ms &  474.7 ms & 149.8 ms &  3.45 \\
Pro & 12 & 12/12 (100\%) &  48/48  &  482.7 ms &  633.2 ms & 202.1 ms &  6.89 \\
Pro & 16 & 15/16  (94\%) &  63/64  &  940.1 ms & 3992.9 ms & 404.8 ms &  9.28 \\
Pro & 20 & 14/20  (70\%) &  71/76  &  990.5 ms & 4089.9 ms & 421.8 ms &  9.34 \\
\bottomrule
\end{tabular}
\end{table}

Table~\ref{tab:capacity} is our primary capacity result. It shows:
\begin{enumerate}
  \item \textbf{Flash: all calls complete up to $24$ concurrent calls; failures start at $28$.} From $1$ to $20$
        calls, median E2E stays between $214$ and $324\text{ ms}$ (p95 $\le 569\text{ ms}$) and CPU grows roughly
        linearly ($0.32\text{ vCPU/call}$). At $24$ calls all $96$ turns succeed but latency rises sharply (p50
        $683\text{ ms}$, p95 $1179\text{ ms}$). At $28$ calls $4$ calls fail with voice-synthesis errors.
  \item \textbf{Pro: all calls complete up to $12$ concurrent calls; failures start at $16$.} At $12$ calls p50 is
        $483\text{ ms}$ and p95 $633\text{ ms}$; at $16$ calls one call fails.
  \item \textbf{Co-location.} The simulated callers (including their own speech synthesis) share the same
        $16\text{-vCPU}$ VM; we did not measure the limits with callers on another machine.
\end{enumerate}

\begin{figure}[t]
\centering
\includegraphics[width=\textwidth]{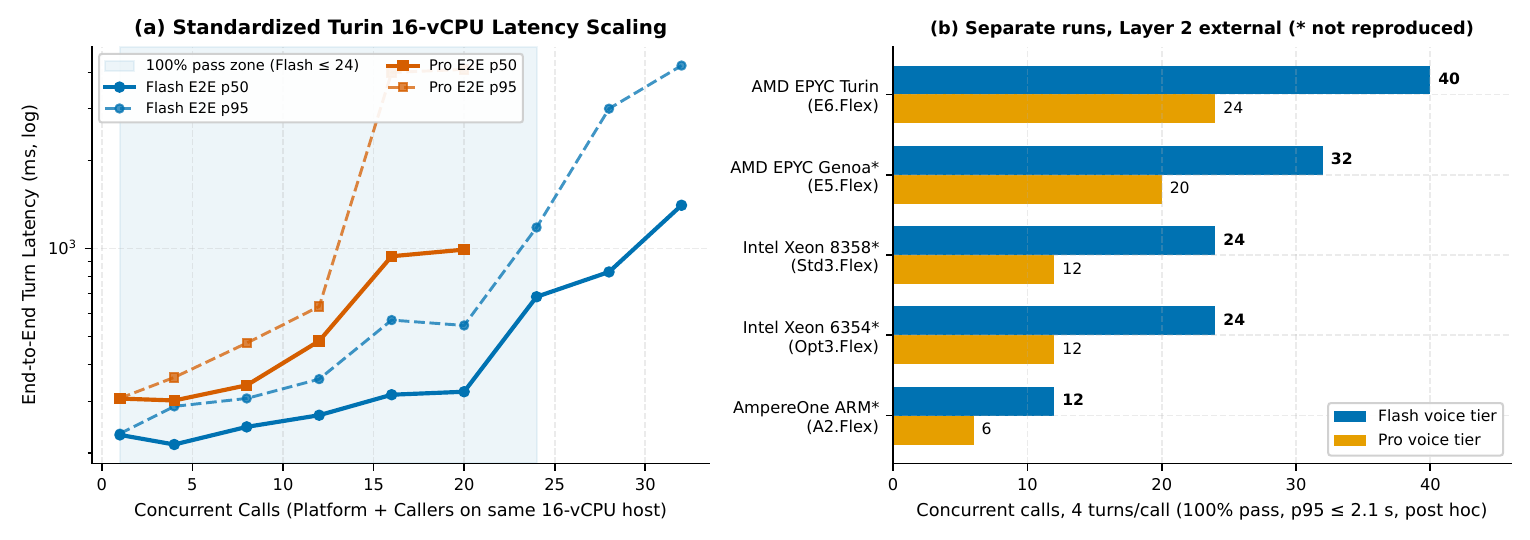}
\caption{Left: E2E latency (\texttt{p50} and \texttt{p95}, turn closure to first audio) in the standardized Turin sweep
with co-located callers (Table~\ref{tab:capacity}). Right: maximum concurrent calls in the separate, exploratory high-packing runs
(Layer~2 external, $4$ turns/call, post-hoc criterion p95 $\le 2.1\text{ s}$; Appendix~\ref{sec:explore}); architectures
marked * are preliminary and not reproducible from the released data.}
\label{fig:capacity}
\end{figure}

\subsection{Production deployment results}\label{sec:prod}
The measurements above come from a dedicated benchmark machine (Turin). To check that the deployed service behaves the
same way, we load-tested the production Ermis Voice API (Listen Flash and Listen Pro, \opt{latency} profile, the default at the time,
$8\text{ kHz}$). The load-generating client ran inside the same cloud as the service, so these numbers exclude
public-internet and PSTN transit. Latency is measured at the client from the end of the simulated caller's speech to
the first agent audio. We ran two scenarios: a sustained run ($16$ calls $\times$ $25$ turns) and a realistic run in
which a real fast commercial LLM, \texttt{Gemini 2.5 Flash}~\cite{gemini25flash} (no reasoning, at most $120$ output
tokens, $4$~s timeout with a scripted fallback), played the customer's AI on every turn, with varied call lengths
($30\%$ of calls with $2$ caller turns, $50\%$ with $4$--$6$, $20\%$ with $10$--$12$; a $0.8$--$3.0$~s pause before each
caller turn) and a peak of $8$ to $48$ concurrent calls. The session had no intents configured, so Ermis Decide
resolved no turn and every turn went to the LLM, the worst case for LLM usage. Table~\ref{tab:prod} summarises the
results.

\begin{table}[t]
\centering\footnotesize
\setlength{\tabcolsep}{3pt}
\caption{Production API load tests (\opt{latency} profile, $8\text{ kHz}$). Latency: end of caller speech to
first agent audio, measured at the client.}
\label{tab:prod}
\begin{tabularx}{\textwidth}{@{}>{\raggedright\arraybackslash}p{0.27\textwidth}>{\raggedright\arraybackslash}p{0.17\textwidth}>{\raggedright\arraybackslash}p{0.21\textwidth}>{\raggedright\arraybackslash}X@{}}
\toprule
Scenario & Completed & Latency & Notes \\
\midrule
Sustained: $16$ calls $\times$ $25$ turns ($5$ min) & 16/16 calls, 400/400 turns & p50 $0.36$ s / p95 $0.43$ s (max $0.55$ s) & First synthesized audio p95 $45$ ms; no audio interruptions \\
Realistic: \texttt{Gemini 2.5 Flash} as customer AI, varied call lengths, peak $8\to48$ calls & All complete: 8/8, 16/16, 24/24, 32/32, 48/48 calls ($47$--$248$ turns) & p50 $1.07\text{--}1.13$ s, p95 $1.19\text{--}1.93$ s (LLM included) & $\approx0.45$ s Ermis Voice + $\approx0.65$ s LLM; no synthesis failures \\
\bottomrule
\end{tabularx}
\end{table}

Two observations follow:
\begin{enumerate}
  \item \textbf{Sub-half-second turns under sustained load.} With $16$ concurrent calls of $25$ turns each over five
        minutes, all $16$ calls and $400$ turns completed, with end-of-speech-to-first-audio p50 $0.36\text{ s}$ and p95
        $0.43\text{ s}$ (maximum $0.55\text{ s}$); first synthesized audio stayed at p95 $45\text{ ms}$ and no call had an
        audio interruption.
  \item \textbf{Realistic load: up to 48 calls with a real LLM.} With \texttt{Gemini 2.5 Flash} answering every turn and
        varied call lengths, all calls completed at every level ($8/8$, $16/16$, $24/24$, $32/32$, $48/48$; $47$, $83$,
        $114$, $153$ and $248$ turns). End of speech to first reply audio had p50 $1.07$, $1.10$, $1.13$, $1.08$ and
        $1.09\text{ s}$ and p95 $1.19$, $1.87$, $1.93$, $1.66$ and $1.32\text{ s}$: about $0.45\text{ s}$ of Ermis Voice
        plus about $0.65\text{ s}$ of LLM round trip (p50 $0.62\text{--}0.66\text{ s}$, p95 $0.72\text{--}0.76\text{ s}$).
        Transcription p50 was $0.20\text{--}0.26\text{ s}$ (p95 $0.30\text{--}0.40\text{ s}$), the decision step p50
        $0.16\text{ s}$ (p95 $0.21\text{--}0.23\text{ s}$) and first synthesized audio p50 $43\text{--}48\text{ ms}$; the
        p95 peaks at $16$ and $24$ calls come from a few slow syntheses. There were no synthesis failures. Because call
        lengths vary, $N$ is the peak number of calls opened, not $N$ calls active throughout. The service scales
        horizontally where more concurrent calls are needed.
\end{enumerate}

\subsection{Compute cost versus list price}\label{sec:costscope}
Compute cost and price are often conflated; Table~\ref{tab:costscope} keeps them apart, each with what it includes and
excludes. All values are those derived in this report; no external figure is used. We do not report an operating-cost
estimate, because its assumptions (headroom, time-of-day scaling, the Layer~2 service) are not documented here.

\begin{table}[t]
\centering\footnotesize
\setlength{\tabcolsep}{3pt}
\caption{Two cost categories, with scope. Compute cost uses the reference capacity (Table~\ref{tab:capacity}) and
the Turin list price ($\text{US\$ }0.304/\text{h}$); $\text{US\$ }1 \approx \text{R\$ }5.58$.}
\label{tab:costscope}
\begin{tabularx}{\textwidth}{@{}>{\raggedright\arraybackslash}p{0.17\textwidth}>{\raggedright\arraybackslash}p{0.25\textwidth}>{\raggedright\arraybackslash}p{0.27\textwidth}>{\raggedright\arraybackslash}X@{}}
\toprule
Category & Value (US\$/min) & Includes & Excludes \\
\midrule
(1) Compute cost of the voice layer & Flash ($24$ calls): $0.00021$ at $100\%$, $0.00070$ at $30\%$ utilisation; Pro
($12$ calls): $0.00042$ and $0.0014$ & Listening, echo handling, turn detection, recognition, synthesis (and the
rule-based Layer~2 of the sweep) on one Turin VM & Ermis Decide service, customer's LLM, telephony, redundancy, egress,
recording \\
\addlinespace[2pt]
(2) List price (Nov.\ 2026) & Production R\$~$0.15$ ($\approx 0.027$); Enterprise on request & Recognition, Ermis Decide, voice synthesis & Customer's LLM, telephony \\
\bottomrule
\end{tabularx}
\end{table}

\textbf{Closing the loop with the hierarchy.} The hierarchy of Section~\ref{sec:decide-llm} is what keeps the LLM
out of this budget. With an LLM on every turn, \texttt{Gemini 2.5 Flash} at its list price adds
$\text{US\$ }0.00045/\text{min}$ (Table~\ref{tab:decide-llm}), about $0.6\text{--}2.1\times$ the Flash compute cost
itself at $100\%$ to $30\%$ utilisation; with Ermis Decide it adds $\text{US\$ }0.0000054/\text{min}$, under $1\%$ of
the Flash compute cost at $30\%$ utilisation. Compute cost should be compared with compute cost and price with price, for the same scope; we do not have
per-stream compute costs for GPU-hosted speech models, so we make no quantitative compute-cost comparison with them.
The derivation of these figures, their sensitivity to utilisation, other cloud CPUs and published prices of commercial
platforms are in Appendix~\ref{app:econ}.

\section{Comparisons with external systems}\label{sec:compare}
This section compares Ermis Voice with published systems on Full-Duplex-Bench v3 and reports an English telephone
battery. Published prices of commercial platforms, with their scopes, are in Appendix~\ref{app:prices}.

\subsection{Full-Duplex-Bench v3: multi-step tool calling under real human disfluency}

\begin{table}[t]
\centering\footnotesize
\setlength{\tabcolsep}{2.5pt}
\caption{Full-Duplex-Bench v3~\cite{fdbv3} ($100$ human-recorded queries with natural disfluencies from $12$ speakers across
$4$ domains and $12$ mock API functions). Published cloud systems vs.\ Ermis Voice on CPU ($8\text{ kHz}$ $\mu$-law)
with an English Zipformer~\cite{yao2024zipformer} fast recogniser + metadata-only domain agents derived strictly from \texttt{mock\_apis.py} schemas (\opt{custom\_intents} and \opt{vocabulary}, without reading test utterances) + \texttt{Gemini 2.5 Flash}~\cite{gemini25flash} on Layer~3 ($100/100$ answered).}
\label{tab:task}
\begin{tabular}{lrrrr}
\toprule
System ($N=100$) & Pass@1 & Interrupt rate $\downarrow$ & Latency $\downarrow$ & Tool sel.\ acc. \\
\midrule
GPT-Realtime (cloud GPU, 24 kHz) & .600 & 13.5\% & 6.89 s & --- \\
Gemini Live 3.1 (cloud TPU, 24 kHz) & .540 & 19.2\% & 4.25 s & --- \\
Cloud Cascade (Whisper + GPT-4o + OpenAI TTS) & .450 & 33.0\% & 10.12 s & --- \\
Ultravox v0.7 (cloud GPU) & .410 & 47.9\% & 8.40 s & --- \\
\midrule
Ermis Voice (CPU, 8 kHz, EN Zipformer) + Gemini 2.5 Flash & .480 & 46.5\% (46/99) & 5.77 s & .909 \\
\bottomrule
\end{tabular}
\end{table}

Table~\ref{tab:task} reports Ermis Voice on all $100$ queries of Full-Duplex-Bench v3 using \texttt{Gemini 2.5 Flash}
on Layer~3 and \opt{profile="balanced"} with \opt{custom\_intents} and \opt{vocabulary} derived strictly from the $12$
tool schemas in \texttt{mock\_apis.py} (without inspecting test utterances). The response rate reached $100/100$,
tool-selection accuracy reached $0.909$ ($0.927$ on hard queries), and argument accuracy reached $0.558$, yielding
\textbf{Pass@1 $= 0.480$} ($0.583$ easy, $0.412$ medium, $0.433$ hard; $0.680$ finance, $0.552$ e-commerce, $0.450$
travel/identity, $0.231$ housing) at $5.77\text{ s}$ average latency --- outperforming the Cloud Cascade ($0.450$,
$10.12\text{ s}$) and Ultravox v0.7 ($0.410$, $8.40\text{ s}$). The $46.5\%$ ($46/99$) interruption rate reflects the
untuned $16\text{ kHz}$ wideband English fast recogniser on $8\text{ kHz}$ disfluent pauses.

\textbf{A diagnostic negative control: reasoning cannot rescue degraded listening.} Rather than an unexplained
shortfall, the gap between Ermis Voice ($0.480$ Pass@1, $46.5\%$ interruption rate) and the $24\text{ kHz}$ cloud
baselines (GPT-Realtime $0.600$, Gemini Live~3.1 $0.540$) serves as an empirical ablation of our central thesis. To test
whether strong Layer~3 reasoning can compensate for an uncalibrated acoustic layer, we evaluated the English build with
an untuned $16\text{ kHz}$ wideband Zipformer over $8\text{ kHz}$ $\mu$-law audio without English slot normalisation
(which yields $64.0\%$ first-text WER on telephone audio in Section~\ref{sec:enbattery}). The resulting divergence is
stark: Layer~3 (\texttt{Gemini 2.5 Flash}) still selects the correct tool $90.9\%$ of the time and outperforms both the
Cloud Cascade ($0.450$, $10.12\text{ s}$) and Ultravox~v0.7 ($0.410$, $8.40\text{ s}$) on CPU, yet fragmented
$8\text{ kHz}$ transcripts trigger $46.5\%$ premature interruptions and collapse argument accuracy to
$0.558$---especially in entity-heavy domains such as housing ($0.231$) and travel/identity ($0.450$). Strong LLM
reasoning cannot overcome a mismatched telephony listening layer.

\subsection{English simulated telephone battery}\label{sec:enbattery}
To isolate the effect of telephony-specific acoustic calibration under controlled noise, we ran an English diagnostic contrast ($4$ English agents $\times$ $8$ personas $\times$ clean / noisy / bad
channels, seed $0$; $92$ calls, although the full grid has $96$ cells---the $4$ missing calls are all on the clean
channel: they are the noisy-environment persona, whose channel is raised one level by design, and the same four cells
are absent from the $92$-call Portuguese matrices) on the Xeon machine with the untuned English configuration. The agent
and all simulated callers, including the background babble, use native en-US voices. Across the $92$ calls (including English
background babble at $12\text{--}22\text{ dB}$ SNR), $54\%$ reached the end ($87\%$ on billing) and strict rule
completion was $39.1\%$ ($36/92$, $95\%$ Wilson CI $29.8\text{--}49.3\%$; $65\%$ on scheduling, $52\%$ on billing,
$39\%$ on IVR routing, $0\%$ on pizza ordering), with $6\%$ unheard utterances and $0$ false barge-ins. $24\%$ of agent
turns were cut short ($18\%$ clean, $13\%$ noisy, $38\%$ bad channel) and the recognizer produced $51$ phantom
utterances, $39$ of them on the bad channel. Unlike the Portuguese configuration---which uses a dedicated Portuguese
telephone recognizer and domain-tuned normalization rules---the experimental English build used a general-purpose
recognizer at $8\text{ kHz}$ without English slot post-processing, with a word error rate of $31.9\%$ ($21.9\%$ clean,
$21.4\%$ noisy, $47.3\%$ bad channel). In a subsequent run adding an untuned $16\text{ kHz}$ pretrained English streaming Zipformer~\cite{yao2024zipformer} as the fast recognizer, $8\text{ kHz}$ $\mu$-law WER rose to $64.0\%$ on the first transcript ($56.2\%$ final), lowering strict completion to $13\%$ ($12/92$; $35\%$ reached the end; $1.52\text{ s}$ p50 client latency; $0$ false barge-ins). Contrasted with the calibrated Portuguese pipeline ($71\text{--}76\%$ rule completion), the drop to $39.1\%$ (and $13\%$ with the untuned $16\text{ kHz}$ Zipformer) quantifies the cost of deploying wideband ASR on $8\text{ kHz}$ telephony without domain normalisation.

\section{Discussion}

\subsection*{What the evidence supports}
Our experiments support the claim that listening and turn-boundary control account for most observed telephony failures:
in the oracle split, $32$ of the $48$ failed calls failed only with audio ($13\%$, $95\%$ CI $9.6\text{--}18.2\%$, vs.\
$2\%$ with perfect text), and completion drops from $81\%$ on clean lines to $58\%$ on bad channels
(Section~\ref{sec:ptbattery}; latency was not varied in that experiment). With the three-layer hierarchy, the LLM was
needed in only $0.7\%$ of caller turns; the success difference against calling an LLM on every turn was $+5.4$ points
($95\%$ CI $-4.4$ to $+15.1$; equivalence not established), while median turn latency fell by $0.59\text{ s}$
($0.54\text{--}0.64$) in the paired study (Section~\ref{sec:decide-llm}).

Operationally, one $16\text{-vCPU}$ Turin VM sustains $24$ Flash or $12$ Pro calls with co-located callers at a
voice-layer compute cost of $\text{US\$ }0.00021\text{--}0.0014/\text{min}$ depending on tier and utilisation
(Section~\ref{sec:cost}); this follows from running on CPUs and keeping the LLM out of $99.3\%$ of turns. Published
prices of commercial platforms are compared in Appendix~\ref{app:prices}.
In turn-taking, Ermis Voice incurs fewer false takeovers than open GPU full-duplex models on pauses and backchannels
(Full-Duplex-Bench v1.0) and reaches end-of-turn operating points whose bootstrap intervals overlap those of GPT
Realtime~2 in Portuguese (\texttt{eot-bench}).

\subsection*{What the evidence does not support}
The results do not show that Ermis Voice's audio stack beats an open cascade on turn-taking timing: with the same
fast LLM, an open CPU cascade answers as many smooth turns on Full-Duplex-Bench v1.0 ($0.995$ vs.\ $0.955$) and the
stack leads only on user interruption ($1.000$ vs.\ $0.915$), in single runs (Section~\ref{sec:turns}). Nor do they show that SDK options beyond the transcription profile improve
completion on the current engine (Section~\ref{sec:stt-modes}).

Likewise, we do not claim lower latency or higher naturalness: GPU full-duplex models respond in
$0.07\text{--}0.40\text{ s}$ on wideband audio, whereas Ermis Voice's production median ($0.36\text{ s}$) is measured
differently and is not shown to be lower, and our CPU voices have not been compared with cloud or GPU voices in a
human listening test (Section~\ref{sec:quality} reports only a predicted MOS). Finally, agentic tool use depends
directly on Layer~3: with a fast tool-calling LLM (\texttt{Gemini 2.5 Flash}) and schema-derived domain agents, Ermis
Voice answered $100\%$ of Full-Duplex-Bench v3 queries, with tool-selection accuracy $0.909$ and Pass@1 $48\%$ at $5.77\text{ s}$ average
latency (above the GPT-4o cloud cascade at $45\%$, though with a $46.5\%$ interruption rate under the untuned English
fast recogniser at $8\text{ kHz}$).

\subsection*{Design and methodological implications}
A single end-of-turn number can mislead: configurations with close calibrated latency differ by up to
$3.7\times$ in raw false cut-offs on human speech, and the simulated battery does not show it
(Section~\ref{sec:eot-trap}). Turn-boundary changes should be checked on human speech, with calibrated latency, raw
false cut-offs and decision latency reported together.

In the speed-versus-accuracy trade-off, recogniser quality mattered more than the waiting policy: replacing the fast
recogniser raised task success by $10.9\text{--}13.0$ points at equal latency, while, with the current recognisers, the
profiles differ in median latency (up to about $0.4\text{ s}$) but not significantly in success
(Table~\ref{tab:stt-modes}). On human speech, however, the faster profile closed the turn on $45.0\%$ of mid-turn
pauses against $17.8\%$ for \opt{balanced} (Table~\ref{tab:eot}), which is why the default is now \opt{balanced}. This reinforces listening as the primary bottleneck: what the agent hears matters more
than how long it waits for a second reading.

From a systems-engineering perspective, isolating raw audio at the edge (exchanging only typed WebSocket events and
commands) and cutting LLM calls to $0.7\%$ of turns (Section~\ref{sec:decide-llm}) delivers more than unit-cost savings:
it guarantees flow determinism and operational stability on commodity CPUs, offering a scalable counterpoint to
monolithic ``everything-in-one-GPU-multimodal-model'' designs. This separation between Voice Layer and Reasoning
Layer is consistent with the Full-Duplex-Bench v3 result with \texttt{Gemini 2.5 Flash} on Layer~3 ($0.909$
tool-selection accuracy and $0.48$ Pass@1 over the $8\text{ kHz}$ telephone channel, Table~\ref{tab:task}).

\textbf{Positioning.} Ermis Voice is a CPU-based telephony voice layer that delegates open-ended reasoning to the
customer's LLM and answers transactional turns below it. Its case rests on listening and turn-boundary control over
$8\text{ kHz}$ lines and on commodity CPUs with most turns answered without an LLM, not on being the fastest or
most natural-sounding stack.
Table~\ref{tab:suitability} summarises the workload regimes where the architecture fits or falls out of scope.

\begin{table}[t]
\centering\footnotesize
\setlength{\tabcolsep}{3pt}
\caption{Architectural suitability of Ermis Voice by workload profile, grounded in the evidence of this report.}
\label{tab:suitability}
\begin{tabularx}{\textwidth}{@{}p{0.31\textwidth} l X@{}}
\toprule
Workload profile / requirement & Suitability & Evidence and rationale \\
\midrule
Transactional PT-BR telephony ($8\text{ kHz}$: scheduling, billing, slot capture) & \textbf{Recommended} & Dual-STT, default \opt{balanced} ($62.0\%$ judge / $71.7\%$ rule, Table~\ref{tab:stt-modes}; $17.8\%$ raw false cut-offs on human pauses, Table~\ref{tab:eot}); precise reading for flagged entities \\
Diurnal-peak operations, GPU-constrained or high-volume & \textbf{Recommended} & $24$ Flash / $12$ Pro calls per $16$-vCPU Turin VM ($\text{US\$ }0.00021\text{--}0.0014/\text{min}$, Table~\ref{tab:costscope}) \\
Deterministic enterprise flows paired with own backend/LLM & \textbf{Recommended} & Audio isolated at edge; $99.3\%$ of caller turns resolved without LLM (Section~\ref{sec:decide-llm}) \\
Task-oriented English telephony ($8\text{ kHz}$) & \textbf{Experimental} & No dedicated $8\text{ kHz}$ EN phone recogniser or EN slot normalisation yet (Section~\ref{sec:enbattery}) \\
Open-ended broadband chat ($16\text{--}24\text{ kHz}$) or expressive voice priority & \textbf{Out of scope} & GPU full-duplex models reply in $0.07\text{--}0.40\text{ s}$; naturalness not tested via human MOS \\
\bottomrule
\end{tabularx}
\end{table}

\section{Lessons learned}
\begin{itemize}
  \item \textbf{Measure where calls fail before optimising latency.} The text-oracle replay was the single most
        informative experiment: $32$ of $48$ failed calls failed only with audio (Section~\ref{sec:ptbattery}).
  \item \textbf{Check turn-taking on human speech.} Simulated callers rarely hesitate; the profile that tied on
        simulated calls closed the turn on $45.0\%$ of human pauses (Section~\ref{sec:eot-trap}).
  \item \textbf{Not calling the LLM shortens turns.} In the paired study, answering through Ermis Decide lowered median turn
        latency by $0.59\text{ s}$ (Section~\ref{sec:decide-llm}).
  \item \textbf{Waiting phrases matter only when the LLM is slow.} With a fast LLM they rarely fire and turn-taking
        rates barely change without them; any pipeline can adopt them (Section~\ref{sec:turns}).
  \item \textbf{Small paired studies settle only large effects.} At $N=92$ per arm the $11\text{--}13$-point gain of
        the new Listen Flash is significant, while the $\le4$-point differences between profiles are not
        (Section~\ref{sec:stt-modes}); smaller effects need A/A runs and larger samples.
\end{itemize}

\section{Threats to validity and limitations}\label{sec:limits}
Authorship and conflict of interest are stated at the start of Section~\ref{sec:method}.

\textbf{Internal validity.}
(1)~The multi-turn batteries use simulated callers with a synthetic channel and stitched hesitations rather than live
customer calls. The channel levels were set to approximate call-centre WER, but the calibration was not verified, and
the first-text WER on the clean channel in the capacity runs was $35\text{--}42\%$.
(2)~The LLM judge used for some completion metrics has not been validated against human annotation; the
rule-verified metrics are the primary ones.
(3)~The transcription-modes study (Table~\ref{tab:stt-modes}) uses one seed and $92$ calls per arm, with Wilson, McNemar, Newcombe and bootstrap
intervals; without an A/A run we do not know how many calls flip between two runs of the same configuration.
(4)~The Portuguese battery spans several engine releases up to \texttt{0.5.3}; the oracle breakdown accounts for $95\%$
of the $240$ paired calls, and the remaining $5\%$ are not attributed.
(5)~On \texttt{eot-bench}, the operating points are tuned on the reported turns; held-out calibration keeps the latency
but the achieved false cut-off rate exceeds the budget in a large share of splits (Table~\ref{tab:eot-ci}); on Turin in
the production configuration no profile reaches the 5\% budget in English.
(6)~The Full-Duplex-Bench v1.0 rows in Table~\ref{tab:fdb} come from one run each, without intervals across runs;
differences of a few points (e.g.\ $0.955$ vs.\ $0.995$ on smooth turns) are likely within run-to-run noise. The
cascade runs on an offline timeline, so its pause and backchannel rates are not comparable with Ermis Voice's, and the
cascade with a naive filler was not run.
(7)~The $40$-call capacity figure comes from a separate run with Layer~2 off the machine and a post-hoc criterion; the
other cloud architectures are not reproducible from the released data. Capacity runs measure session errors, not task
completion or recognition quality under load.

\textbf{Construct validity.}
(1)~On \texttt{Full-Duplex-Bench} v1.0 and v3, the Xeon runs are used only for functional metrics; on v1.0 only takeover rates are reported, and task outcomes
(reply relevance) are out of scope because they mostly measure the LLM. On v3 the pass rate reflects the Layer~3 LLM
and the pipeline together.
(2)~The capacity ``E2E'' metric starts at turn closure, not at the end of the caller's speech, so it is lower than
caller-perceived latency; only the production numbers (Section~\ref{sec:prod}) are caller-side.
(3)~In Table~\ref{tab:latpstn}, Ermis Voice's production $360\text{ ms}$ p50 was measured with the client in the same
cloud, without an LLM and without PSTN transit, so it is not comparable with the third-party PSTN numbers.
(4)~The production tests used simulated callers and a single configuration (the \opt{latency} profile, then the default); they
establish latency and stability under $16$ sustained calls and in the realistic run with a real LLM and varied call
lengths up to $48$ concurrent calls ($48/48$, $n=248$ turns at the top level, Ermis Decide resolving no turns); one run
per scenario, not task completion on live traffic.

\textbf{External validity.}
(1)~The platform's production workload is Brazilian Portuguese; the English battery used an untuned configuration. The
simulated callers use only two synthetic en-US voices; the caller's accent should be controlled in English evaluations.
(2)~Published baselines on \texttt{eot-bench} and \texttt{Full-Duplex-Bench} v1.0/v3 were measured on wideband audio
and, for v3, with a different harness. We have run no live PSTN measurements, no commercial baselines under our own
protocol and no human listening test of the voices.

\textbf{Data, licences and privacy.} \texttt{eot-bench}, Full-Duplex-Bench v1.0/v3 and TurnBench contain third-party
human recordings under their own licences; we used them for evaluation only, and the redistribution of any derived
($8\text{ kHz}$) audio must respect those licences before the companion dataset is released. The simulated callers'
voices are synthetic; the dataset release will document which voices were used and confirm that no real person's voice
was cloned without consent. No calls from Ermis Voice customers were used. The private CallCenter (telephone calls) and WPP (voice messages)
sets are not customer calls of Ermis Voice; they are used only as aggregates and are not distributed. Any future use of
customer calls will require a legal basis under Brazil's data protection law (LGPD).

\textbf{Reproducibility.} The evaluation scripts and calibrated audio are to be released (forthcoming); the evaluated
system is a commercial API, so exact reproduction also depends on the availability of engine release \texttt{0.5.3}.

\section{Future work}\label{sec:future}
The directions below concern the evolution of the product in speech naturalness; none of them has results in this
report.
\begin{enumerate}
  \item \textbf{Voice quality and expressiveness.} More natural and expressive Ermis Speak voices over the
        $8\text{ kHz}$ telephone channel, where predicted quality currently drops by about $0.45$ MOS points
        (Section~\ref{sec:quality-speak}).
  \item \textbf{Prosody.} Intonation and rhythm that follow the dialogue act (questions, confirmations, read-back of
        dictated data) rather than a neutral reading.
  \item \textbf{More natural waiting behaviour.} Waiting phrases and pauses that sound like a person thinking while the
        customer's AI or backend is still working, without interrupting or cutting the caller.
  \item \textbf{Human listening evaluation.} Our goal is to complement the predicted MOS with human listening tests of
        the voices and of whole calls, and to close the evaluation gaps listed in Section~\ref{sec:limits} (fairer
        baselines, held-out calibration, repeated runs).
  \item \textbf{Live PSTN validation.} Measuring end-to-end completion and caller-side latency over live carrier PSTN
        trunks outside the cloud, rather than in-cloud session load tests.
\end{enumerate}

\section{Conclusion}
The evidence in this report supports a narrow thesis: in telephone voice agents over $8\text{ kHz}$ lines, task success
is bounded by listening and turn-boundary control; latency and synthesis were not varied. In paired calls with a text
oracle, failures that occur only with audio outnumber failures with perfect text ($13\%$ vs.\ $2\%$, $32$ of $48$
failed calls), and completion falls with channel quality. The three-layer hierarchy let $99.3\%$ of caller turns be
answered without an LLM, with no significant change in task success ($+5.4$ points, $95\%$ CI $-4.4$ to $+15.1$) and a
$0.59\text{ s}$ lower median turn latency. On human speech, calibrated end-of-turn latency alone hid premature
closures: the fastest-deciding profile cut $45.0\%$ of mid-turn pauses against $17.8\%$ for \opt{balanced}, which tied
with it on simulated calls; the production default is now \opt{balanced}.

The voice layer runs on commodity CPUs: the reference capacity is $24$ Flash or $12$ Pro concurrent calls on a dedicated
$16\text{-vCPU}$ Turin VM, the service scales horizontally where needed, and the production API keeps end-of-speech to first
audio at p50 $0.36\text{ s}$ / p95 $0.43\text{ s}$ under $16$ sustained calls; with a real LLM answering every turn
it completed $48/48$ calls at a median of $1.1\text{ s}$ end of speech to reply. Because most turns need no LLM and
the voice layer runs on CPUs, its compute cost is $\text{US\$ }0.0002\text{--}0.0014/\text{min}$; published prices of
commercial platforms are compared in Appendix~\ref{app:econ}. Several comparisons still need fairer
baselines, held-out calibration and repeated runs before stronger claims can be made (Section~\ref{sec:limits}); the
product's next steps in speech naturalness are outlined in Section~\ref{sec:future}.

\bibliographystyle{plain}
\bibliography{refs}

\clearpage
\appendix
\section{Operational economics}\label{app:econ}
This appendix collects the cost derivations, exploratory capacity runs on other cloud CPUs and published prices that
support Section~\ref{sec:cost}. Prices are list prices at the stated access dates; values marked as our estimate are
derived by us from published token prices.

\subsection{Cost derivation and utilisation sensitivity}\label{app:econ-deriv}
The compute cost per call minute of the voice layer is
\[
c_{\text{min}} = \frac{C_{\text{VM}}}{60\,u\,N},
\]
where $C_{\text{VM}}$ is the OCI list price of the VM per hour, $u$ the average utilisation and $N$ the number of
concurrent calls. With the Turin list price ($\text{US\$ }0.304/\text{h}$) and the reference capacity
(Table~\ref{tab:capacity}), Flash ($N=24$) gives $\text{US\$ }0.00021/\text{min}$ at $u=100\%$ and
$\text{US\$ }0.00070/\text{min}$ at $u=30\%$, and Pro ($N=12$) $\text{US\$ }0.00042$ and $\text{US\$ }0.0014/\text{min}$
(Table~\ref{tab:costscope}). The exploratory $40$-call run (Appendix~\ref{sec:explore}) would give
$\text{US\$ }0.00013$--$0.00042/\text{min}$ but is not used as a reference.

\textbf{Sensitivity to diurnal utilisation and LLM savings.} Under typical contact-centre traffic swings (business-hour
peaks and overnight troughs), the effective voice-layer compute cost scales inversely with average utilisation
$u \in (0, 1]$ as $c_{\text{eff}}(u) = c_{100\%}/u$: on the reference Turin VM, the Flash tier
($c_{100\%} = \text{US\$ }0.00021/\text{min}$) ranges from $\text{US\$ }0.00105/\text{min}$ at $u=20\%$ to
$\text{US\$ }0.00026/\text{min}$ at $u=80\%$, without idle dedicated-GPU penalties when CPU capacity is scaled
horizontally. At the reasoning layer, keeping $99.3\%$ of caller turns inside Layers~1 and~2
(Section~\ref{sec:decide-llm}) cuts the LLM share of per-minute cost by roughly $99\%$ compared with calling an LLM on
every turn: for \texttt{Gemini 2.5 Flash} as measured in Section~\ref{sec:decide-llm} ($\text{US\$ }0.00045/\text{min}$
every-turn), spend drops to $\text{US\$ }0.0000054/\text{min}$; for a reasoning model $10\times$ pricier per token
($\sim\text{US\$ }0.0045/\text{min}$ every-turn), Ermis Decide caps the LLM surcharge at roughly
$\text{US\$ }0.00005/\text{min}$.

\subsection{Exploratory: higher packing and other cloud CPUs}\label{sec:explore}

The results in this subsection were obtained under different conditions from the reference sweep
(Section~\ref{sec:turin-ref}) and are reported as exploratory. They are not capacity claims and are not used anywhere
else in the report except where marked.

\textbf{Higher packing on the same Turin VM.} In separate runs with a different worker configuration, Layer~2 running as
an external service (its CPU not counted) and $4$ turns per call, Flash completed $40/40$ calls (p50 $833\text{ ms}$, p95
$2081\text{ ms}$) and failed at $48$; Pro completed $24/24$ (p50 $768\text{ ms}$, p95 $2026\text{ ms}$).
\emph{Acceptance criterion}: every call and every turn succeeds and E2E p95 $\le 2.1\text{ s}$. This criterion was set
after the runs and sits at the edge of the measured tail (p95 $2.08\text{ s}$ for Flash at $40$), so it would not
survive a pre-specified threshold with any margin. Promoting this figure would require a criterion fixed in advance,
callers off the machine, the Layer~2 CPU counted, and repeated runs.

\paragraph{Other cloud CPUs (preliminary, not reproduced).}\label{sec:oci-cell}
Table~\ref{tab:cloudcpus} lists the separate high-packing runs on five $16\text{-vCPU}$ OCI instance types ($4$ turns per call, Flash and Pro, Layer~2 external). Only the Turin rows can be checked against the raw data
released with this report; the Genoa, Xeon 8358, Xeon 6354 and AmpereOne rows are preliminary measurements whose raw
logs are not released, and we make no claim about which architectural feature explains the differences. The cost column
uses $c_{\text{min}}$ of Appendix~\ref{app:econ-deriv}.

\begin{table}[t]
\centering\footnotesize
\setlength{\tabcolsep}{2.2pt}
\caption{Separate high-packing runs on five $16\text{-vCPU}$ OCI instance types ($8\text{ OCPUs} = 16\text{ vCPUs}$ on
x86; $16$ cores on AmpereOne). Layer~2 external, $4$ turns/call, post-hoc criterion: all calls and turns succeed and
p95 $\le 2.1\text{ s}$. Latency is E2E as in Table~\ref{tab:capacity}. $c_{\text{min}}$ is compute cost per call minute
of the voice layer only at $100\%$ and $30\%$ utilisation (OCI list prices, Nov.\ 2026). $^\dagger$Preliminary; raw data
not released.}
\label{tab:cloudcpus}
\begin{tabular}{llrrrrrr}
\toprule
 & & VM Cost & Voice & Max & Calls/ & Latency & $c_{\text{min}}$ (US\$/min) \\
Processor / OCI Shape (16 vCPU) & ISA & (US\$/h) & Tier & $N$ & vCPU & p50 / p95 & @100\% / @30\% \\
\midrule
AMD EPYC 9J45 (Turin, Zen 5) & AVX-512 & \$0.304 & Fast (Flash) & 40 & 2.50 & 833 / 2081 & \$0.00013 / \$0.00042 \\
\texttt{VM.Standard.E6.Flex} & & & High-Q (Pro) & 24 & 1.50 & 768 / 2026 & \$0.00021 / \$0.00070 \\
\addlinespace[2pt]
AMD EPYC 9J14 (Genoa, Zen 4)$^\dagger$ & AVX-512 & \$0.304 & Fast (Flash) & 32 & 2.00 & 1279 / 1721 & \$0.00016 / \$0.00053 \\
\texttt{VM.Standard.E5.Flex} & & & High-Q (Pro) & 20 & 1.25 & 1191 / 1766 & \$0.00025 / \$0.00084 \\
\addlinespace[2pt]
Intel Xeon Platinum 8358$^\dagger$ & AVX-512 & \$0.368 & Fast (Flash) & 24 & 1.50 & 1094 / 1455 & \$0.00026 / \$0.00085 \\
\texttt{VM.Standard3.Flex} & & & High-Q (Pro) & 12 & 0.75 & 916 / 1463 & \$0.00051 / \$0.00170 \\
\addlinespace[2pt]
Intel Xeon Gold 6354 (3.6 GHz)$^\dagger$ & AVX-512 & \$0.480 & Fast (Flash) & 24 & 1.50 & 895 / 1419 & \$0.00033 / \$0.00111 \\
\texttt{VM.Optimized3.Flex} & & & High-Q (Pro) & 12 & 0.75 & 681 / 1223 & \$0.00067 / \$0.00222 \\
\addlinespace[2pt]
AmpereOne A192-32X (ARM)$^\dagger$ & Neon & \$0.176 & Fast (Flash) & 12 & 0.75 & 1188 / 1599 & \$0.00024 / \$0.00081 \\
\texttt{VM.Standard.A2.Flex} & & & High-Q (Pro) & 6 & 0.38 & 935 / 1291 & \$0.00049 / \$0.00163 \\
\bottomrule
\end{tabular}
\end{table}

\subsection{Published prices of commercial platforms}\label{app:prices}
Table~\ref{tab:latpstn} lists published per-minute prices (from the vendors' official pricing pages, accessed 5 December 2026) and, for reference, caller-side
PSTN voice-to-voice latencies published by OpenBenchmarks~\cite{openbenchmarks}. The Ermis Voice rows are \emph{not}
measured the same way and are kept in a separate block: they come from our production load test without an LLM and
without PSTN transit (Section~\ref{sec:prod}), whereas the third-party latencies are end-to-end over real PSTN calls and
include each platform's LLM. We have not yet run Ermis Voice through the OpenBenchmarks protocol, so no latency ranking
between the two blocks should be inferred.

\begin{table}[t]
\centering\footnotesize
\setlength{\tabcolsep}{2pt}
\caption{Published prices of commercial voice-agent platforms and the Ermis Voice list price (vendor pages accessed 5 Dec.\ 2026,
$\text{US\$ }1 \approx \text{R\$ }5.58$). Third-party latencies are caller-side PSTN measurements with LLM
from~\cite{openbenchmarks}. Scopes differ: see the right-hand column.}
\label{tab:latpstn}
\begin{tabularx}{\textwidth}{@{}lrr>{\raggedright\arraybackslash}p{0.25\textwidth}>{\raggedright\arraybackslash}X@{}}
\toprule
Platform / API & p50 (ms) & p95 (ms) & Headline price & What the per-minute figure includes \\
\midrule
Telnyx Voice AI & 1296 & 1856 & $\text{US\$ }0.05/\text{min}$ voice engine~\cite{telnyxpricing} & Orchestration + STT + TTS; LLM per token; vendor all-in estimate $\approx\text{US\$ }0.06/\text{min}$, telephony extra \\
ElevenLabs Agents & 1424 & 1768 & $\text{US\$ }0.08/\text{min}$~\cite{elevenlabspricing} & Call minutes; LLM billed separately \\
Bland AI & 1520 & 2248 & $\text{US\$ }0.12\text{--}0.14/\text{min}$~\cite{blandpricing} & Connected minutes (Build / Start plans); STT + LLM + TTS bundled \\
Vapi & 1558 & 2008 & $\text{US\$ }0.05/\text{min}$ (platform fee)~\cite{vapipricing} & $\text{US\$ }0.08\text{--}0.13/\text{min}$ with STT + LLM + TTS (vendor estimate); telephony extra \\
Retell AI & 1740 & 2259 & $\text{US\$ }0.055/\text{min}$ (voice infra)~\cite{retellpricing} & $\text{US\$ }0.07\text{--}0.31/\text{min}$ with STT + LLM + TTS (vendor range) \\
OpenAI Realtime & --- & --- & audio tokens $\$32/\$64$ per 1M (in/out; mini $\$10/\$20$)~\cite{openaipricing} & \emph{Our estimate}: $\text{US\$ }0.07\text{--}0.25/\text{min}$ incl.\ model (mini: $\$0.02\text{--}0.05$), from the token prices and typical audio tokens per conversation minute \\
\midrule
\multicolumn{5}{l}{\emph{Ermis Voice (not measured like the rows above: no PSTN transit, no LLM)}} \\
Ermis Voice, production API & 360 & 430 & R\$ 0.15/min (Production list); Enterprise on request & $\text{US\$ }0.027$; STT + Ermis Decide + TTS; no LLM, no telephony \\
\bottomrule
\end{tabularx}
\end{table}

\begin{figure}[t]
\centering
\includegraphics[width=0.78\textwidth]{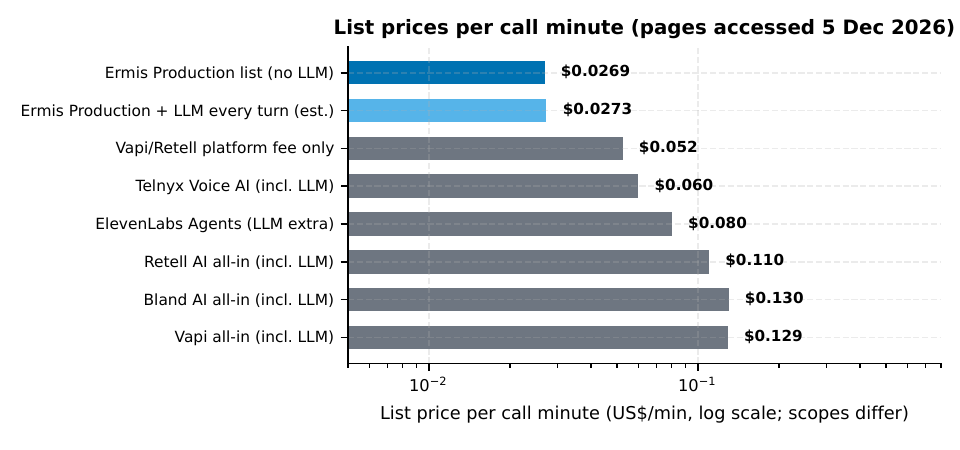}
\caption{List prices per call minute; the scopes differ (competitor all-in prices include an LLM; Ermis Voice is shown
without an LLM (list price) and with the measured cost of calling an LLM on every turn, US\$~$0.00045$/min with
\texttt{Gemini 2.5 Flash} (Section~\ref{sec:decide-llm}) at its Nov.\ 2026 list price ($+1.7\%$ on the Production list
price; with Ermis Decide the LLM adds US\$~$0.0000054$/min). A larger LLM costs more: one ten times as expensive per
token would add about US\$~$0.0045$/min. Competitor values from the vendors' pricing pages (accessed 5 Dec.\ 2026);
see Table~\ref{tab:latpstn}.}
\label{fig:list-price}
\end{figure}

\textbf{Price against price, same scope.} Ermis Voice's Production list price ($\text{US\$ }0.027/\text{min}$) covers
recognition, Ermis Decide and synthesis but not the customer's LLM. The closest like-for-like figure on the competitor
side is the platform fee alone of orchestration platforms such as Vapi and Retell ($\text{US\$ }0.05\text{--}0.055$),
which \emph{excludes} recognition, LLM and synthesis; Ermis Voice's list price is $1.9$--$2.0\times$ lower than that fee
alone ($0.05/0.027$ to $0.055/0.027$). Against the published all-in prices that include an LLM
($\text{US\$ }0.06\text{--}0.31/\text{min}$, Telnyx's estimate to the top of Retell's range) the ratio is $2.2$--$11.5\times$
($0.06/0.027$ to $0.31/0.027$). Enterprise pricing is on request and is not used here. In both cases the customer must add the cost of its own LLM for the turns that need one; turns resolved by Ermis
Decide or the conversation guard need none (Section~\ref{sec:decide-llm}). These ratios compare list prices, not costs.
Figure~\ref{fig:list-price} shows the same prices on a log scale.

\end{document}